\documentclass[10pt,journal,compsoc]{IEEEtran}
\usepackage{amsmath,amsfonts}
\usepackage{algorithmic}
\usepackage{algorithm}
\usepackage{amssymb}
\usepackage{array}
\usepackage[caption=false,font=footnotesize,labelfont=sf,textfont=sf]{subfig}
\usepackage{textcomp}
\usepackage{stfloats}
\usepackage{url}
\usepackage{verbatim}
\usepackage{graphicx}
\graphicspath{{figures/}}
\ifCLASSOPTIONcompsoc
\usepackage[nocompress]{cite}
\else
\usepackage{cite}
\fi
\usepackage{multirow}
\usepackage{framed}
\usepackage{bbding}
\usepackage{pifont}
\usepackage{latexsym}
\usepackage{xcolor}
\usepackage{tabularx}
\usepackage{adjustbox}
\usepackage{booktabs}
\usepackage{needspace}
\usepackage{etoolbox}
\AtBeginDocument{\thickmuskip=5mu\relax}
\begin{document}
	\bstctlcite{IEEEexample:BSTcontrol}
	
	\title{RectifiedSF: Mamba-Fused Rectified Flow for Point Cloud Scene Flow Estimation}
	
	\author{Yiming Chen, Xuezhi Xiang,
		Heqi Xiang, Xiaoheng Li, and Wenwu Wang%
		\thanks{This work was supported in part by the National Natural Science Foundation of China under Grants 62671193 and 62271160, in part by the Heilongjiang Provincial Key R\&D Program Project under Grant 2026ZX01A14, in part by the Natural Science Foundation of Heilongjiang Province, China, under Grant XQ2026F018, and in part by the Fundamental Research Funds for the Central Universities of China under Grant 3072026LJ0802. (Corresponding author: Xuezhi Xiang.)}
		\thanks{Yiming Chen, Xuezhi Xiang, and Xiaoheng Li are with the School of Information and Communication Engineering, Harbin Engineering University, Harbin 150001, China (e-mail: xiaoshao@hrbeu.edu.cn; xiangxuezhi@hrbeu.edu.cn; lixiaohengy@hrbeu.edu.cn).}
		\thanks{Heqi Xiang is with the Department of Computer Science, University of Toronto, Toronto, ON M5S 2E4, Canada (e-mail: claire.xiang@mail.utoronto.ca).}
		\thanks{Wenwu Wang is with the Centre for Vision, Speech and Signal Processing, University of Surrey, Guildford, Surrey, GU2 7XH, United Kingdom (e-mail: w.wang@surrey.ac.uk).}}
	
	\markboth{RectifiedSF: Mamba-Fused Rectified Flow for Point Cloud Scene Flow Estimation}%
	{Chen \MakeLowercase{\textit{et al.}}: RectifiedSF}
	
	\IEEEtitleabstractindextext{%
		\begin{abstract}
			3D scene flow estimation recovers per-point motion between consecutive point clouds, where ambiguous cross-frame correspondences remain a central obstacle. Existing diffusion-based methods estimate scene flow via conditional denoising, where training reference paths are typically curved and update directions vary with generation time. We propose RectifiedSF, to the best of our knowledge the first Rectified Flow framework for LiDAR scene flow, which formulates estimation as continuous probability transport from noise to target flow. Linear interpolation between noise and target samples constructs straight reference paths with a constant velocity target for each pair, while direct scene flow prediction captures inter-point motion relationships and determines continuous update directions from the difference between predicted and current estimates. To adapt to changing matching states, dynamic guidance conditioning combines source features with implicit geometric conditioning and cross-frame matching conditioning updated from the flow estimate, while a dual-branch Mamba predictor integrates local point cloud geometry with global motion context through spatial and feature orderings via gated fusion. Experiments on FlyingThings3D, KITTI, Waymo Open, and Argoverse demonstrate the effectiveness of the framework. With few parameters, RectifiedSF achieves state-of-the-art EPE3D of 0.0059 m and 0.0232 m on KITTI\textsubscript{s} and KITTI\textsubscript{o}, trained solely on synthetic data without KITTI fine-tuning.
		\end{abstract}
		
		}
	
	\maketitle
	\IEEEdisplaynontitleabstractindextext
	\IEEEpeerreviewmaketitle
	
	\IEEEraisesectionheading{\section{Introduction}\label{sec:introduction}}
	\IEEEPARstart{3}{D} scene flow estimation recovers per-point motion vectors between two consecutive point cloud frames. It provides a basic representation for dynamic scene understanding~\cite{Three-Dimensional} and supports applications including perception for autonomous driving~\cite{sni,Translo}, robotic manipulation~\cite{Toolflownet}, and 4D scene reconstruction~\cite{Gaus,Neuralpci}. In real-world LiDAR data, point sparsity, irregular sampling, and occlusion make reliable local correspondences difficult to establish. Consequently, recovering accurate scene flow from incomplete local observations remains a key challenge.

Learning-based scene flow estimation has advanced through discriminative regression and iterative refinement. FlowNet3D~\cite{FlowNet3D} established end-to-end scene flow learning from raw point clouds using hierarchical PointNet++ features~\cite{pointnet++}. Subsequent methods introduced pyramid cost volumes~\cite{pointpwc}, optimal transport matching~\cite{flot}, and iterative refinement~\cite{PV-RAFT,MSBRN}. However, most existing methods rely primarily on local correspondence evidence, making them highly prone to mismatches in regions with similar geometric features, while correspondences can even be missing in occluded regions. In warping-based iterative refinement frameworks, the network typically warps the source point cloud according to the current scene flow and recomputes cross-frame correspondences. Consequently, initial estimation errors inevitably accumulate across subsequent steps, severely constraining downstream matching and refinement performance.

\begin{figure*}[!t]
	\centering
	\includegraphics[width=0.95\linewidth]{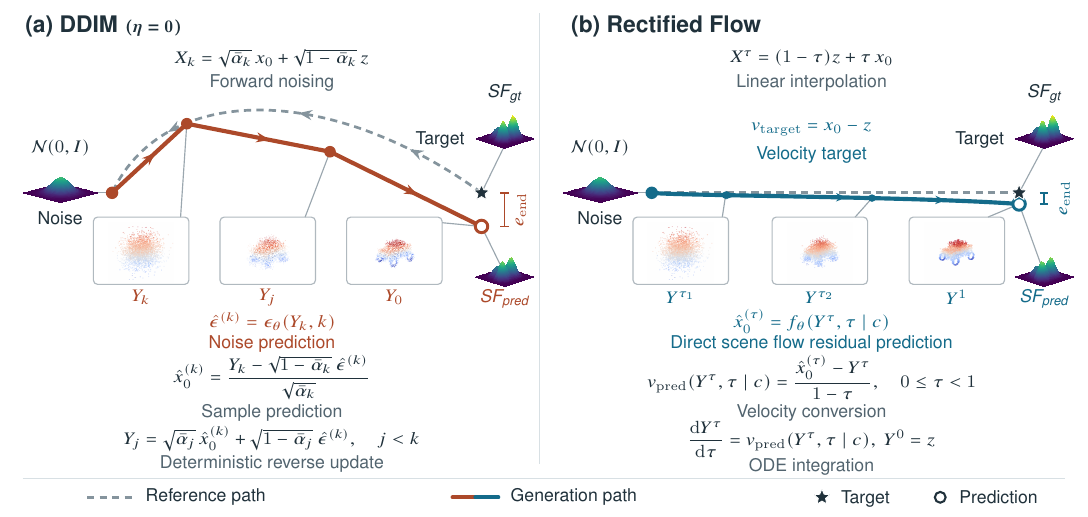}
	\caption{Schematic comparison of the conditional reference and generation paths of DDIM and Rectified Flow. Gray dashed and colored solid lines denote reference and generation paths, while stars and open circles mark the target scene flow $x_0$ and final prediction, respectively. $X$ and $Y$ denote reference and generation states, $z$ is the initial noise, and $e_{\mathrm{end}}$ is the $\ell_2$ endpoint error. (a) With $\eta=0$, DDIM performs deterministic reverse updates across discrete steps over reference states from the forward noising schedule by estimating $x_0$ from predicted noise. (b) Rectified Flow linearly interpolates reference states with constant velocity target $v_{\mathrm{target}} = x_0 - z$ and generates flow by integrating the learned velocity field. Linear reference paths simplify velocity regression and reduce few-step discretization error~\cite{Flowmatching,RF}.}
	\label{architecture}
\end{figure*}

Generative modeling offers a different route for scene flow estimation. To alleviate estimation errors caused by unreliable correspondences, DifFlow3D~\cite{difflow3d} performs hierarchical scene flow refinement via conditional denoising and estimates per-point uncertainty, laying a foundation for generative models in scene flow estimation. DiffSF~\cite{diffsf} combines global matching transformers with diffusion models, while GenFlow3D~\cite{GenFlow3D} applies diffusion models to point cloud sequences through a multi-scale conditioned decoder. These methods all adopt a Variance Preserving (VP) forward noising process. For a given pair of noise and target samples, the training reference path constructed by the noise schedule is typically curved, so the update direction needed to approach the target along the path varies with generation time. Lipman et al.~\cite{Flowmatching} note that linear reference paths with constant direction help simplify vector field regression. Fig.~\ref{architecture} illustrates these two types of reference paths using Denoising Diffusion Implicit Models (DDIM)~\cite{song2021ddim} as an example. Motivated by this observation, we design the training path so that scene flow along the reference path approaches the ground truth along a fixed direction, supervising continuous refinement with a simpler velocity target.

We formulate scene flow estimation as continuous probability transport from a noise distribution to a target scene flow distribution, characterizing update directions during generation through a learned conditional velocity field. Specifically, following the path construction of Rectified Flow~\cite{RF}, we perform linear interpolation between noise and target samples, defining a straight reference path with a constant velocity target for each sample pair. Along this path, the distance between the scene flow and the ground truth decreases linearly with generation time. Following the data prediction perspective in~\cite{li2025backtobasics}, we directly predict scene flow and determine continuous update directions from the difference between the prediction and the current scene flow estimate. Linear conditional reference paths simplify the learning target of the velocity field, while direct scene flow prediction is designed to help the network capture inter-point motion relationships and use them for progressive scene flow refinement.

Based on the analysis above, we propose RectifiedSF, a conditional generative framework for point cloud scene flow estimation. During scene flow refinement, the current estimate determines the warped positions of the source point cloud, which in turn affects correspondence search between the two frames. To adapt to changing point cloud matching states, we construct dynamic guidance conditioning that updates with the scene flow estimate, comprising implicit geometric conditioning, source point cloud features, and cross-frame matching conditioning. Implicit geometric conditioning incorporates the current estimate and historical motion cues into local geometric representations, source point cloud features provide the geometric structure of the source frame, and cross-frame matching conditioning consists of cross-frame motion features extracted via dynamic correlation. Implicit geometric conditioning and cross-frame matching conditioning update with the scene flow estimate and jointly guide subsequent prediction together with source point cloud features.

Beyond local geometric and matching evidence, scene flow exhibits structured dependencies across points. For points on the same rigid object, the flow is governed by a shared rotation and translation, giving their joint motion a low-dimensional structure~\cite{li2022rigidflow}. Spatial adjacency alone does not capture these dependencies. Nearby points can belong to different moving objects, while points with related motion can be spatially distant. To model both local and non-local dependencies, we propose a dual-branch Mamba predictor, motivated by Mamba's global sequence modeling capability~\cite{mamba}, the application of Mamba to dynamic point cloud sequences in Mamba4D~\cite{Mamba4D}, and feature-induced ordering for global motion propagation in FlowMamba~\cite{flowmamba}. The spatial-ordering branch leverages spatial proximity to organize feature propagation. The feature-ordering branch propagates motion information beyond spatial neighborhoods according to feature correlations. We integrate the outputs of both branches through gated fusion so that prediction can leverage both local point cloud geometry and global motion context.

RectifiedSF unifies continuous transport, dynamic guidance conditioning, and global motion propagation into a single scene flow refinement process. The dual-branch Mamba predictor propagates motion information and predicts scene flow using the dynamic guidance conditioning under the current estimate. The predictions determine continuous update directions, and the updated scene flow estimate is in turn used to construct the conditioning required for the next refinement round, coupling scene flow prediction with guidance conditioning updates.

The main contributions of this work are summarized as follows:
\begin{itemize}

\item We propose RectifiedSF, to the best of our knowledge the first Rectified Flow generative framework for LiDAR point cloud scene flow estimation. We construct conditional training reference paths toward the ground-truth scene flow via linear interpolation, defining a constant velocity target for each pair of noise and target samples. By directly predicting scene flow, the network captures inter-point motion relationships and determines continuous update directions from the difference between the prediction and the current estimate.

\item We propose a dynamic guidance conditioning that updates implicit geometric conditioning encoding current and historical motion cues, together with cross-frame matching conditioning from dynamic correlation, and fuses them with source point cloud features.

\item We propose a linear-scan-complexity dual-branch bidirectional Mamba predictor that integrates spatial ordering and learned feature ordering via gated fusion to combine local point cloud geometry with global motion context.

\item Experiments on FlyingThings3D, KITTI, Waymo Open, and Argoverse establish state-of-the-art accuracy on KITTI, the best accuracy among the compared methods on Waymo Open under the target-domain protocol, the best EPE3D on Argoverse, and highly competitive accuracy on FlyingThings3D, while maintaining favorable computational efficiency. Trained only on synthetic data without KITTI fine-tuning, RectifiedSF generalizes well to real-world scenes.

\end{itemize}

\section{Related Work}

\subsection{Point Cloud Scene Flow Estimation}

Learning-based point cloud scene flow estimation has progressed across local feature matching, hierarchical refinement, and global correspondence modeling. FlowNet3D~\cite{FlowNet3D} learns cross-frame motion embeddings with hierarchical PointNet++ features~\cite{pointnet++}, while FlowNet3D++~\cite{flownet3d++} adds geometric losses. PointPWC-Net~\cite{pointpwc} combines feature pyramids, point cloud warping, and cost volumes for coarse-to-fine refinement, whereas HPLFlowNet~\cite{hplflownet} introduces a permutohedral lattice for large-scale point clouds. FLOT~\cite{flot} formulates matching as optimal transport, and HCRF-Flow~\cite{hcrf} imposes higher-order geometric consistency. PV-RAFT~\cite{PV-RAFT} and MSBRN~\cite{MSBRN} iteratively update flow through recurrent architectures, Bi-PointFlowNet~\cite{Bi-PointFlowNet} learns bidirectional motion, and FlowStep3D~\cite{flowstep3d} unrolls iterative optimization for self-supervised estimation. When iterative refinement warps the source point cloud or queries correlated features from the current estimate, initial estimation errors propagate into subsequent matching and refinement.

Transformer-based methods expand correspondence context, where SCTN~\cite{SCTN} combines sparse convolution with global self-attention, PT-FlowNet~\cite{Pt-flownet} applies point transformers throughout the estimation pipeline, and GMSF~\cite{gmsf} performs one-shot global matching with hybrid local, global, and cross-frame transformers. Dense global attention captures long-range dependencies at the cost of quadratic pairwise interactions, whereas local attention lowers cost by restricting interactions to neighborhoods.

Recent works strengthen motion priors, supervision, temporal modeling, and LiDAR generalization. RigidFlow~\cite{li2022rigidflow} and VoteFlow~\cite{VoteFlow2025} incorporate local rigidity into self-supervised learning, where VoteFlow estimates shared regional motion via differentiable voting. ZeroFlow~\cite{zeroflow} distills optimization-generated pseudo labels, 3DSFLabelling~\cite{3dsflabelling} generates pseudo labels for real-world scenes, and SeFlow~\cite{seflow} introduces self-supervised objectives for autonomous driving. DeltaFlow~\cite{DeltaFlow2025}, Flow4D~\cite{flow4d}, and TeFlow~\cite{TeFlow2026} exploit multi-frame sequences via efficient temporal modeling, 4D voxel representations, and temporally consistent supervision, respectively, while SynFlow~\cite{SynFlow2026} scales training with synthetic LiDAR sequences and UniFlow~\cite{UniFlow2026} trains jointly across real-world datasets for cross-sensor generalization.

From the perspective of physical scene dynamics, EulerFlow~\cite{EulerFlow2025} fits a neural Eulerian velocity field over an observation sequence and integrates the learned ordinary differential equation, while Floxels~\cite{Floxels2025} replaces the coordinate network with a voxel grid and uses multi-frame losses to reduce test-time optimization cost. Because correspondences remain ambiguous or missing under similar local geometry and occlusion, conditional generative models offer an alternative route for modeling scene flow and prediction uncertainty.

\subsection{Flow Matching and Rectified Flow}

Both diffusion models and Flow Matching formulate generation as continuous-time transport from a prior distribution to a data distribution, whereas the two formulations construct intermediate dynamics differently. Diffusion models learn data distributions through iterative denoising~\cite{ddpm} across segmentation~\cite{denoising,semantic,diffusioninst}, object detection~\cite{diffusiondet}, 3D motion prediction~\cite{can}, point cloud registration~\cite{se3}, and point cloud generation and completion~\cite{dpm,pvd}. For scene flow, DifFlow3D~\cite{difflow3d} introduces hierarchical conditional denoising with per-point uncertainty, DiffSF~\cite{diffsf} pairs global matching transformers with diffusion sampling and estimates uncertainty from multiple flow hypotheses, and GenFlow3D~\cite{GenFlow3D} extends diffusion estimation and prediction to point cloud sequences using historical motion. Because these scene flow diffusion methods rely on a Variance Preserving forward noising process, the training reference path for each noise and target sample pair is curved and varies in direction over generation time~\cite{Flowmatching}.

Flow Matching learns a velocity field along a prescribed probability path without simulating generation during training~\cite{Flowmatching}, whereas Rectified Flow constructs intermediate states via linear interpolation between noise and target samples so that each sample pair follows a straight conditional reference path with a constant velocity target, where samples are generated by integrating the learned velocity field~\cite{RF}. In structured prediction, conditional Flow Matching is adapted to monocular depth by DepthFM~\cite{Depthfm} and to image and video depth estimation by CH3Depth~\cite{ch3depth}. Most closely related in 3D, Rectified Point Flow~\cite{rpf} learns a pointwise velocity field that transports noisy point coordinates toward assembled target positions to recover part poses for registration and shape assembly, whereas RectifiedSF transports noise toward target scene flow to generate 3D motion vectors between two point cloud frames.

Following the clean-data prediction perspective of JiT~\cite{li2025backtobasics}, which exploits the lower-dimensional intrinsic structure of clean data relative to noise targets, RectifiedSF directly predicts scene flow to capture inter-point motion relationships and determines continuous update directions from the difference between the prediction and the current scene flow estimate. Because updated scene flow estimates alter the warped source point positions used for cross-frame correspondence search, RectifiedSF constructs dynamic guidance conditioning that updates implicit geometric conditioning encoding current and historical motion cues together with cross-frame matching conditioning from dynamic correlation, and combines both with source point cloud features to guide prediction.

\subsection{State Space Models for Point Clouds}

State space models (SSMs) provide global sequence modeling with linear complexity in sequence length, where Mamba~\cite{mamba} introduces input-dependent selective state spaces and Vision Mamba~\cite{bimamba} incorporates bidirectional scans. Because point clouds are unordered, serialization governs which geometric relationships remain accessible during propagation, as explored by PointMamba~\cite{pointmamba} via Hilbert and Trans-Hilbert curves, UniMamba~\cite{unimamba} via Z-order serialization with spatial and channel aggregation, and Mamba3D~\cite{mamba3d} via local norm pooling with bidirectional state space modeling.

For dynamic point clouds and scene flow, Mamba4D~\cite{Mamba4D} disentangles spatial and temporal modeling for point cloud videos, FlowMamba~\cite{flowmamba} introduces feature-induced ordering with iterative bidirectional state space updates for global motion propagation, and MambaFlow~\cite{mambaflow} guides voxel-to-point feature reconstruction using point offsets. Existing designs emphasize either feature-induced propagation or voxel-to-point decoding rather than jointly leveraging spatial and feature orderings inside a generative predictor.

RectifiedSF uses a dual-branch Mamba predictor that combines spatial and feature orderings via linear-complexity bidirectional scans and gated fusion to integrate local point cloud geometry with global motion context. This design extends the feature-induced propagation of FlowMamba with a complementary spatial pathway and differs from the voxel-to-point decoding of MambaFlow by using state space modeling directly within the generative flow predictor.

\section{Method}

\begin{figure*}[!t]
	\centering
	\includegraphics[width=0.78\linewidth]{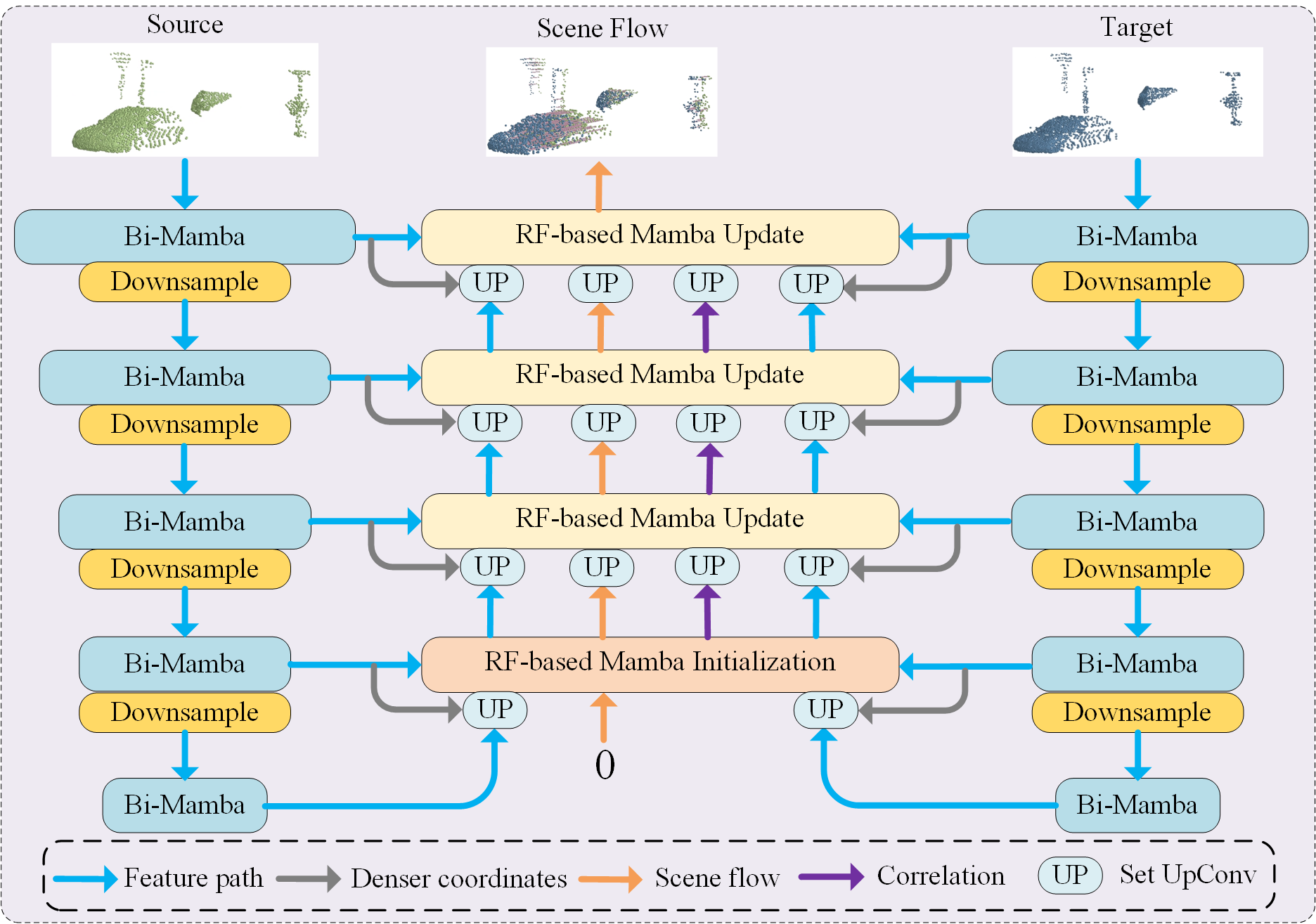}
	\caption{Overall architecture of RectifiedSF. The hierarchical Mamba encoder sorts input point clouds, captures long-range dependencies via Mamba, and downsamples features across levels. At lower resolutions, the Rectified Flow-based Mamba initialization module produces initial flow and flow features, which are upsampled and progressively refined by the iterative update module via multi-scale coarse-to-fine connections.}
	\label{base}
\end{figure*}

\begin{figure*}[!t]
	\centering
	\includegraphics[width=0.90\linewidth]{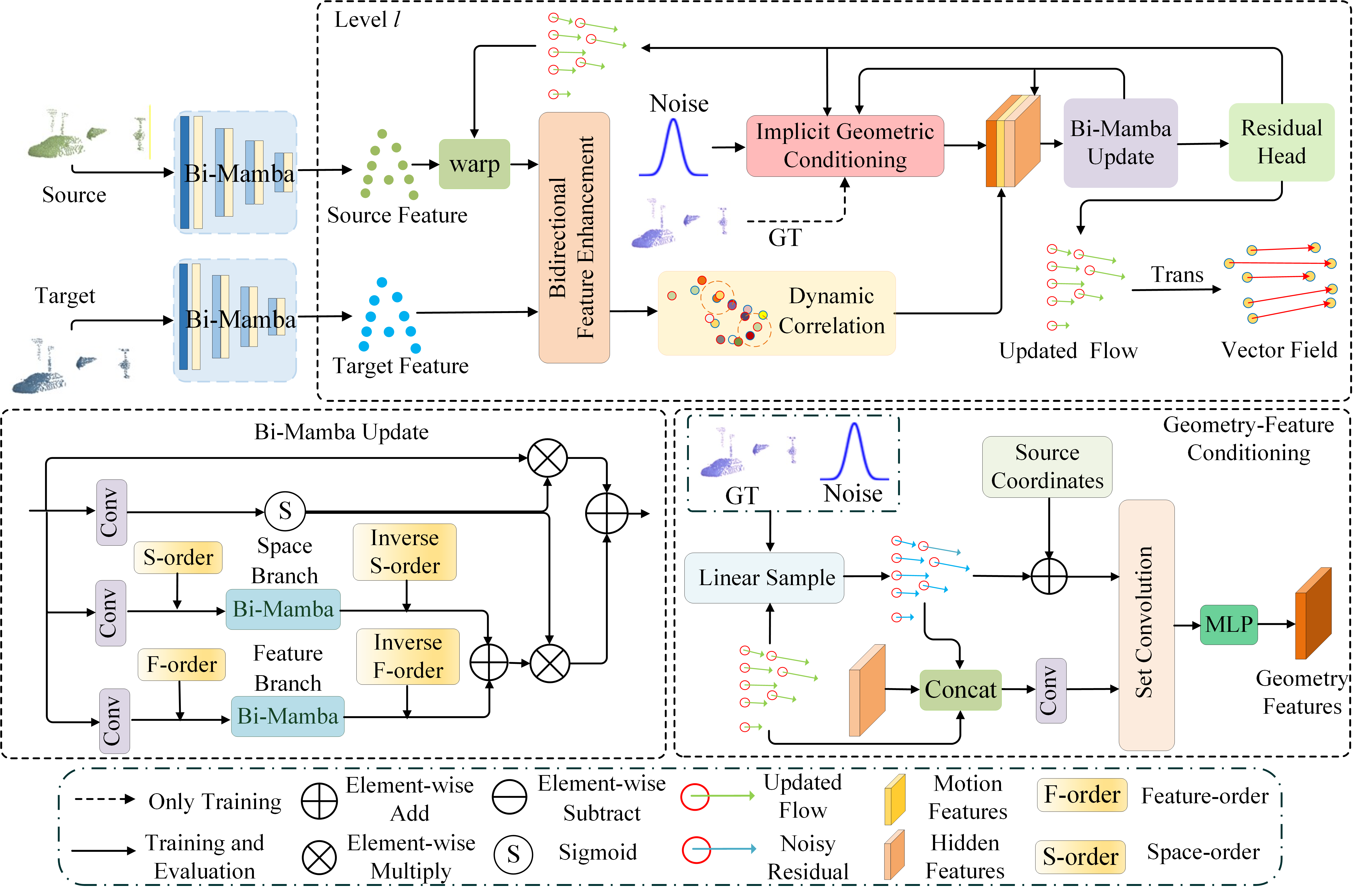}
	\caption{Conditional Rectified Flow architecture at level $l$. Multi-scale encoder features pass through bidirectional feature enhancement and dynamic correlation to generate cross-frame matching conditioning. The implicit geometric conditioning module warps source coordinates with the intermediate residual state and applies Set Convolution, combining with source features and matching conditioning to form dynamic guidance conditioning. The dual-branch Mamba predictor merges spatially and feature-ordered bidirectional scans via gated fusion to directly predict the target scene flow residual, while linear interpolation defines a constant velocity target during training for velocity-guided refinement.}
	\label{RF}
\end{figure*}

\subsection{Problem Formulation}

Given two consecutive point cloud frames $PC_1=\{x_i\mid i=1,\ldots,n_1\}$ and $PC_2=\{y_j\mid j=1,\ldots,n_2\}$ containing $n_1$ and $n_2$ points, respectively, coordinates $x_i,y_j\in\mathbb R^3$, and ground-truth scene flow $flow_{gt}$, $d$-dimensional point features $pf_i,qf_j\in\mathbb R^d$ are learned inside the network rather than supplied as inputs. Whereas discriminative methods model scene flow $sf\in\mathbb R^{N\times3}$ with $N=n_1$ through deterministic regression $sf=f(PC_1,PC_2)$, a probabilistic view formulates estimation as a conditional generation problem:
\begin{equation}
\label{eq:1}
\bar p(sf\mid PC_1,PC_2)
=\frac{p(PC_2\mid PC_1,sf)p(sf\mid PC_1)}
{p(PC_2\mid PC_1)},
\end{equation}
where ${\bar p(sf\mid PC_1,PC_2)}$ denotes the conditional scene flow distribution, ${p(PC_2\mid PC_1,sf)}$ is the likelihood, ${p(sf\mid PC_1)}$ is the conditional prior, and ${p(PC_2\mid PC_1)}$ is the normalizing evidence.

\subsection{Overall Architecture}

As illustrated in Fig.~\ref{base}, a Mamba-based hierarchical encoder constructs a geometric feature pyramid, after which a bidirectional feature enhancement module and dynamic correlation produce cross-frame motion features at each level. In each refinement round, dynamic guidance conditioning combines source point cloud features with implicit geometric conditioning and cross-frame matching conditioning updated with the current flow estimate, guiding the dual-branch Mamba predictor to predict scene flow directly, from which Rectified Flow determines continuous update directions to update the estimate for the next round.

\subsection{Hierarchical Point Cloud Feature Extraction}

\begin{figure}[ht]
	\centering
	\includegraphics[width=0.8\linewidth]{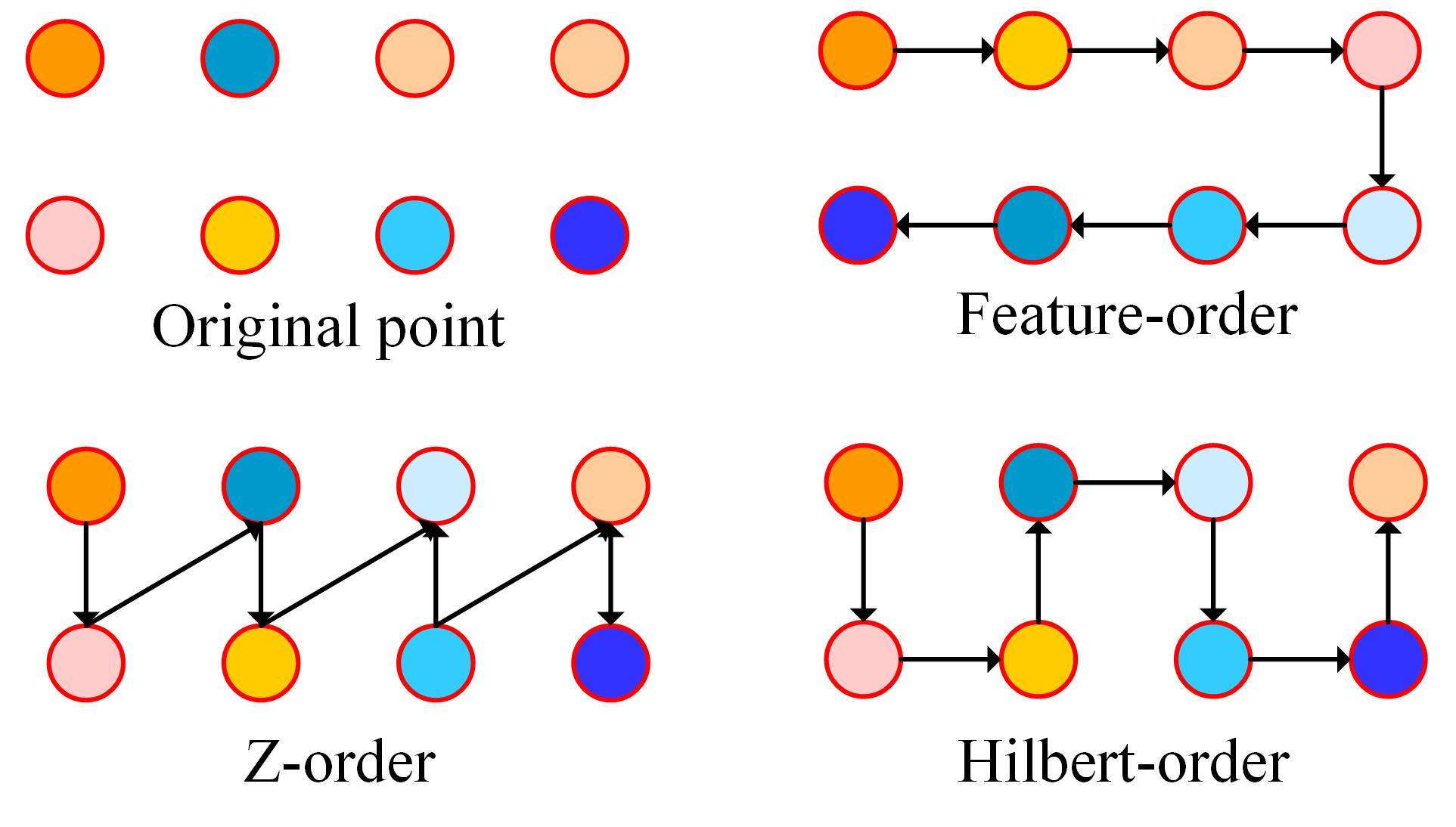} 
	\caption{Point ordering strategies. The figure illustrates Feature-order, Z-order, and Hilbert-order, where Feature-order propagates motion cues beyond spatial neighborhoods, Z-order lowers encoding overhead via fast bitwise operations, and Hilbert-order preserves spatial continuity and neighborhood consistency. Feature ordering is introduced with the predictor in Section~\ref{sec:mamba-predictor}.}
	\label{order}
\end{figure}

We construct a Mamba-based hierarchical encoder that extracts local features through $k$-nearest neighbor (KNN) aggregation and downsampling and applies bidirectional Mamba (Bi-Mamba)~\cite{bimamba} at each level to model long-range feature dependencies. Because unordered point clouds restrict sequence-based dependency modeling, we apply hybrid ordering based on Hilbert and Z-order curves before each Mamba block, as shown in Fig.~\ref{order}. Specifically, Hilbert curve ordering is applied at levels 0 and 1 to preserve global spatial continuity and neighborhood consistency, Z-order curve ordering is adopted at levels 2 and 3 to reduce sorting and encoding overhead through fast bitwise operations while retaining spatial locality, and the default ordering is retained at level 4 where the number of points is small.

In the discrete grid implementation, a space-filling curve defines a bijective mapping $\phi$ between one-dimensional integer indices and 3D discrete grid cells, so the inverse mapping $\phi^{-1}$ assigns each quantized cell a scalar spatial code reflecting traversal order. Given point coordinates $x\in\mathbb R^3$ and grid size $g>0$, the coordinates are quantized to $\lfloor x/g\rfloor$ to compute $\phi^{-1}(\lfloor x/g\rfloor)$. For batch processing, the spatial code is placed in the lower $k_{\mathrm{bit}}$ bits and the batch index $b$ is packed into the higher bits, yielding the following encoding:
\begin{equation}
\label{eq:2}
\operatorname{Encode}(x,b,g)
=(b\ll k_{\mathrm{bit}})\mid\phi^{-1}(\lfloor x/g\rfloor),
\end{equation}
where $\ll$ denotes bitwise left shift and $\mid$ denotes bitwise OR. After sorting features by this encoding and passing the ordered sequence through Bi-Mamba, the output is reordered back to the original default order to maintain cross-layer flow and feature consistency, yielding the global features at layer $l$.

\subsection{Dynamic Correlation}

Large cross-frame displacements place true correspondences outside a local Euclidean neighborhood centered at the original source point position. To exploit prior motion estimates during correspondence search, we warp the source point cloud using the scene flow from the previous iteration and enhance pairwise encoder features at each level through a bidirectional feature enhancement module~\cite{MSBRN} that performs dual-path neighborhood sampling and symmetric feature interaction. Independent 1D convolutions then project source and target features into a shared embedding space, where three-path parallel sampling retrieves semantically relevant target neighbors by feature cosine similarity, geometrically adjacent neighbors by Euclidean distance to the original source position, and motion-aligned neighbors around the warped source position. Concatenating these three lists forms a mixed neighborhood set:
\begin{equation}
\label{eq:3}
\mathcal N_i
=\mathcal N_i^{F}\Vert\mathcal N_i^{S}\Vert\mathcal N_i^{M},
\end{equation}
where $\mathcal N_i^{F}$, $\mathcal N_i^{S}$, and $\mathcal N_i^{M}$ denote the feature, spatial, and motion-aligned index lists of source point $i$, each containing 16 indices, and $\Vert$ denotes concatenation without removing repeated indices, producing 48 entries. Feature aggregation over $\mathcal N_i$ then yields motion-aware features, formulated as:
\begin{equation}
\label{eq:4}
mf_{l,n,i}
=\max_{j\in\mathcal N_i}
\Phi(pf_{l,i},qf_{l,j},y_j-x_i),
\end{equation}
where $pf_{l,i}$ and $qf_{l,j}$ denote the projected source and target features at level $l$, $\Phi$ denotes the shared neighborhood feature mapping, $\max$ denotes channel-wise max pooling, and the relative coordinates $y_j-x_i$ use the original source coordinates $x_i$ even for motion-aligned neighbors retrieved around warped positions. The resulting cross-frame motion feature $mf_{l,n,i}$ at level $l$ and iteration $n$ updates with the scene flow estimate and serves as cross-frame matching conditioning within the dynamic guidance conditioning for the dual-branch Mamba predictor.

\subsection{Conditional Rectified Flow Framework}

RectifiedSF integrates conditional Rectified Flow transport, dynamic generation time sampling, intermediate state sampling, direct scene flow residual prediction, dynamic guidance conditioning, and the dual-branch Mamba predictor. In each refinement round, dynamic guidance conditioning combines source point cloud features with implicit geometric conditioning and cross-frame matching conditioning updated with the scene flow estimate. Guided by these features, the dual-branch Mamba predictor propagates geometric and motion context through spatial ordering, feature ordering, and gated fusion to directly predict the target scene flow residual, which together with the current state determines continuous update directions under joint vector field and scene flow supervision.

\subsubsection{\textbf{Rectified Flow Framework}}

We formulate scene flow estimation as continuous probability transport from a noise distribution to a target scene flow distribution. During training, Rectified Flow constructs straight reference paths between each pair of noise and target samples via linear interpolation and provides a constant velocity target for the conditional velocity field. For point cloud scene flow estimation, we write the conditional transport as follows:
\begin{equation}
\label{eq:5}
\bar v=\frac{\mathrm dX^{\tau}}{\mathrm d\tau}
=v_\theta(X^{\tau}\mid PC_1,PC_2,\tau),
\qquad \tau\in[0,1),
\end{equation}
where $\bar v$ is the velocity, $X^\tau$ is the intermediate state at continuous generation time $\tau$, $v_\theta$ denotes the predicted velocity field with parameters $\theta$, and $X^0, X^1$ are initial and target distribution samples, respectively.

\subsubsection{\textbf{Dynamic Generation Time Sampling}}

\begin{figure}[!ht]
	\centering
	\includegraphics[width=0.88\linewidth]{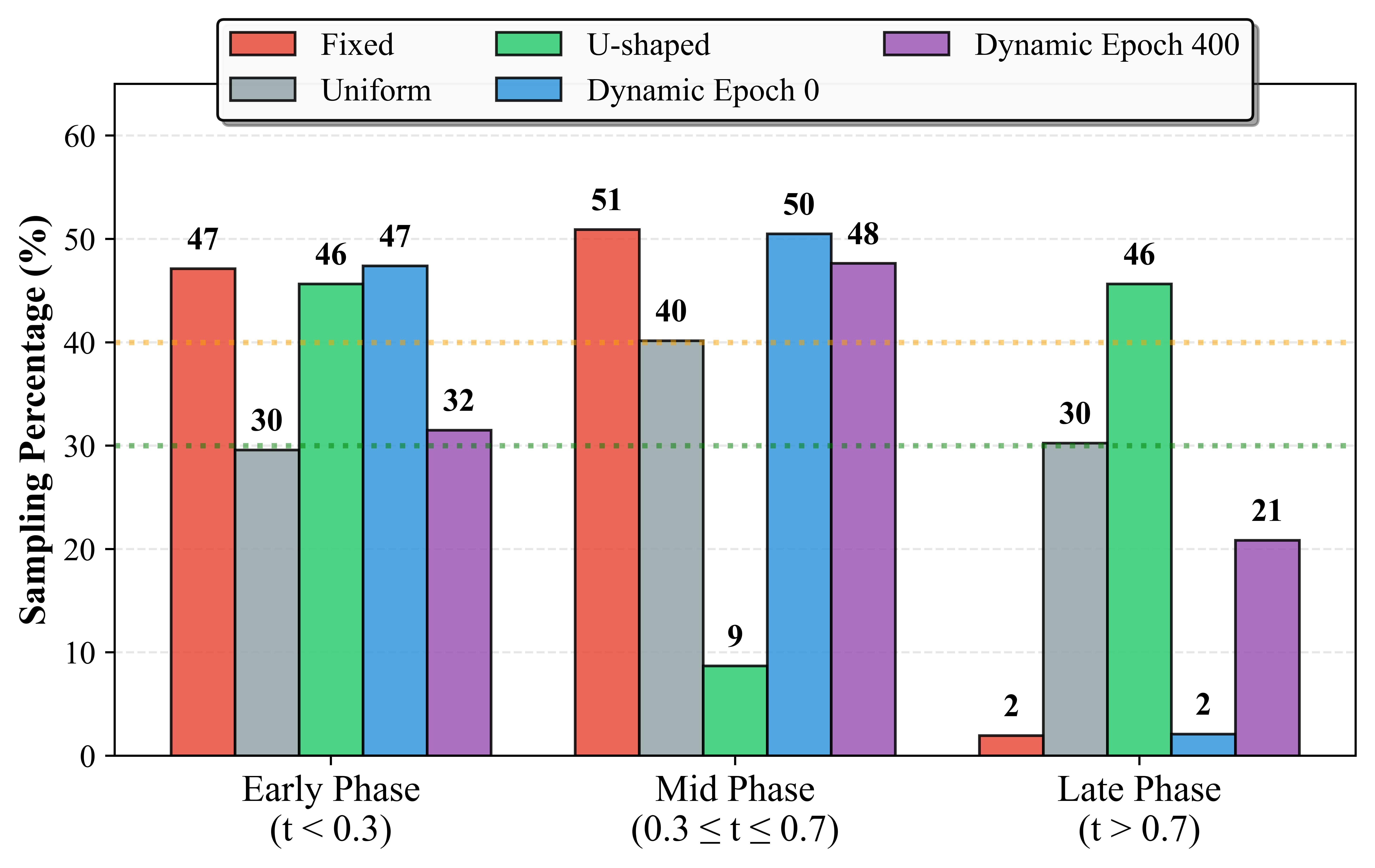} 
	\caption{Sampling proportions of five time sampling strategies across generation time intervals. Red, gray, and green bars represent fixed logit-normal sampling with mean $-0.8$ and standard deviation $0.8$, uniform sampling, and U-shaped sampling with $a=4$, respectively. Blue and purple bars represent dynamic logit-normal sampling at epochs 0 and 400.}
	\label{bar chart}
\end{figure}

Because Rectified Flow trains on randomly sampled time steps $\tau$, the sampling distribution governs how supervision is allocated along the transport path. Uniform sampling ignores differences in learning difficulty across time, whereas U-shaped sampling~\cite{lee2024improving} with $p(\tau)\propto\cosh(a(2\tau-1))$, where $a$ controls endpoint concentration, concentrates on both endpoints, while emphasizing late-path samples with $\tau>0.7$ slows early convergence, and early-biased fixed logit-normal sampling~\cite{esser2024scaling} provides limited supervision near the target endpoint. We therefore adopt dynamic logit-normal sampling whose mean and standard deviation vary linearly with the training epoch, as illustrated in Fig.~\ref{bar chart}, emphasizing early and intermediate time steps for coarse motion learning during initial training and progressively increasing late-step probability for endpoint refinement.

\subsubsection{\textbf{Intermediate State Sampling}}

At level $l$, we sample standard Gaussian noise $e\sim\mathcal N(0,I)$ and set the target to the ground-truth scene flow residual $\Delta flow_{gt}$, defined as the ground-truth scene flow $flow_{gt}$ minus the scene flow estimate from the previous iteration $flow_{l,n-1}$. The reference state $X^\tau$ linearly interpolates between these endpoints. Adding the scene flow estimate from the previous iteration to $X^\tau$ yields the corresponding training reference path in scene flow space. Along this path, the scene flow estimate approaches the ground truth in a fixed direction, and the distance between the estimate and the ground truth decreases linearly with generation time $\tau$. The reference state and its velocity target are defined as follows:
\begin{equation}
\label{eq:6}
X^0=e,
\qquad
X^1=\Delta flow_{gt},
\end{equation}
\begin{equation}
\label{eq:7}
X^\tau=(1-\tau)\cdot X^0+\tau\cdot X^1,
\qquad \tau\in[0,1),
\end{equation}
\begin{equation}
\label{eq:8}
v_{\mathrm{target}}=X^1-X^0.
\end{equation}
This intermediate state sampling is performed only during training.

\subsubsection{\textbf{Direct Scene Flow Residual Prediction}}

Although scene flow is represented by per-point displacement vectors, physical object motion couples neighboring displacements. For a rigid object containing $N_o$ source points with fixed coordinates $x_i\in\mathbb R^3$ and displacements $f_i\in\mathbb R^3$, all points share a common rotation $R\in SO(3)$ and translation $\mathbf t\in\mathbb R^3$, so the compatible joint flow set $\mathcal M_{\mathrm{rigid}}$ is represented as:
\begin{equation}
\label{eq:9}
\mathcal M_{\mathrm{rigid}}
=\left\{
(f_1,\ldots,f_{N_o})\in\mathbb R^{3N_o}\ \middle|\
\begin{gathered}
f_i=(R-I)x_i+\mathbf t,\\
R\in SO(3),\ \mathbf t\in\mathbb R^3
\end{gathered}
\right\},
\end{equation}
where $I$ is the $3\times3$ identity matrix and $SO(3)$ is the 3D rotation group. For fixed source coordinates, the joint flow of each rigid object is governed by at most six degrees of freedom, reflecting the structured nature of the target motion field despite a high-dimensional per-point representation.

To exploit these shared motion relationships, we adopt direct scene flow residual prediction within the Rectified Flow framework. Whereas path velocity is an intermediate quantity in the generation process, the target scene flow residual directly represents the physical displacement that remains to be refined relative to the previous flow estimate. Predicting this residual directly exposes inter-point motion relationships in the learning target and constrains estimation errors in displacement space when sparse observations or measurement noise weaken individual correspondence cues. At each refinement round, the predicted target residual and the current transport state determine the continuous update direction while retaining the same per-point output dimensionality as the derived velocity.

\subsubsection{\textbf{Dynamic Guidance Conditioning}}

At each refinement round, dynamic guidance conditioning combines implicit geometric conditioning, source point cloud features, and cross-frame matching conditioning. Rather than concatenating the intermediate state solely as an external feature, implicit geometric conditioning warps source point coordinates according to the current estimate so that local neighborhoods adapt to evolving motion. Specifically, treating the intermediate state $X^\tau$ as the coarse residual flow $\Delta flow_{\mathrm{coarse}}$, we obtain the coarse flow $flow_{\mathrm{coarse}}$ and warped source coordinates $x_i^\tau$ at generation time $\tau$ as follows:
\begin{equation}
	\label{eq:10}
	\Delta flow_{\mathrm{coarse}}=X^\tau,
\end{equation}
\begin{equation}
	\label{eq:11}
	flow_{\mathrm{coarse}}
	=\Delta flow_{\mathrm{coarse}}+flow_{l,n-1},
\end{equation}
\begin{equation}
	\label{eq:12}
	x_i^\tau=x_i+flow_{\mathrm{coarse}{,i}}.
\end{equation}
Encoding spatial structure on $x_i^\tau$ adapts local geometric conditioning to the evolving estimate and supplies structural cues when individual correspondences are ambiguous.

For feature aggregation, we concatenate the previous hidden features $h_{l,n-1}$, previous flow $flow_{l,n-1}$, and coarse residual flow $\Delta flow_{\mathrm{coarse}}$ into $F_{\mathrm{concat}}^\tau$, then query $k$-nearest neighbors $\mathcal N(i)=\operatorname{KNN}(x_i^\tau,k)$ on the warped coordinates and inject the generation time embedding through Set Convolution to obtain geometric conditioning features $geo_{l,n-1}^\tau$, given by:
\begin{equation}
\label{eq:13}
F_{\mathrm{concat}}^\tau
=\operatorname{Concat}
[h_{l,n-1},flow_{l,n-1},\Delta flow_{\mathrm{coarse}}],
\end{equation}
\begin{equation}
\label{eq:14}
geo_{l,n-1{,i}}^\tau
=\operatorname{SetConv}_{j\in\mathcal N(i)}
\left(F_{\mathrm{concat}{,j}}^\tau,x_i^\tau-x_j^\tau,\tau\right),
\end{equation}
where $\operatorname{SetConv}(\cdot)$ consists of a shared multi-layer perceptron and max pooling. The generation time embedding indicates the current stage so that the predictor adjusts refinement magnitude accordingly, source point cloud features supply source-frame geometry for identifying object boundaries, and cross-frame matching conditioning from dynamic correlation provides correspondence cues updated with the scene flow estimate.

\subsubsection{\textbf{Dual-Branch Mamba Predictor}}

\label{sec:mamba-predictor}

State Space Models and Mamba build upon continuous Linear Time-Invariant (LTI) systems~\cite{mamba} that map a one-dimensional sequence $x(t)\in\mathbb R$ to $y(t)\in\mathbb R$ through a hidden state $h(t)\in\mathbb R^{d_h}$ of dimension $d_h$, represented as:
\begin{equation}
\label{eq:15}
h'(t)=Ah(t)+Bx(t),
\qquad
y(t)=Ch(t),
\end{equation}
where $A$, $B$, and $C$ denote the state transition, input projection, and output projection matrices, respectively. Using a time scale parameter $\Delta$ under Zero-Order Hold (ZOH) discretization with the $d_h\times d_h$ identity matrix $I$ converts $A$ and $B$ into discrete counterparts $\bar A$ and $\bar B$, defined as follows:
\begin{equation}
\label{eq:17}
\bar A=\exp(\Delta A),
\quad
\bar B=(\Delta A)^{-1}(\exp(\Delta A)-I)\Delta B.
\end{equation}
The continuous system in Eq.~\eqref{eq:15} is discretized with state $h_t$, input $x_t$, and output $y_t$ as follows:
\begin{equation}
\label{eq:19}
h_t=\bar Ah_{t-1}+\bar Bx_t,
\qquad
y_t=Ch_t.
\end{equation}
Mamba introduces selectivity by making $\Delta$, $B$, and $C$ depend on the current input, so that input-dependent discrete parameters $\bar A$ and $\bar B$ vary along the sequence and Eq.~\eqref{eq:19} is evaluated through a selective scan.

Taking dynamic guidance conditioning as input, the dual-branch predictor performs bidirectional scans along a spatial-ordering branch using Hilbert curve ordering as in levels 0 and 1 of the encoder, and a feature-ordering branch that sorts points by learned feature scores so that motion cues propagate beyond spatial neighborhoods. The scoring operation is defined as follows:
\begin{equation}
\label{eq:22}
\operatorname{Scores}
=\operatorname{Sigmoid}(\operatorname{MLP}(mf_{l,n},geo_{l,n-1}^\tau,pf_l)),
\end{equation}
where $mf_{l,n}$ and $pf_l$ denote the motion feature at iteration $n$ and source point cloud feature at level $l$, $\operatorname{Sigmoid}(\cdot)$ is the logistic sigmoid, and $\operatorname{MLP}(\cdot)$ consists of fully connected, normalization, and activation layers. As illustrated in Fig.~\ref{RF}, both branches operate inside the Mamba update module, where the feature and hidden state updates are defined as follows:
\begin{equation}
\label{eq:23}
z_{l,n}=\psi([geo_{l,n-1}^\tau,mf_{l,n},pf_l]),
\end{equation}
\begin{equation}
\label{eq:24}
\begin{aligned}
z_{l,n}^{S}&=\operatorname{Bi\text{-}Mamba}_{\mathrm{Sorder}}(z_{l,n}),\\
z_{l,n}^{F}&=\operatorname{Bi\text{-}Mamba}_{\mathrm{Forder}}(z_{l,n}),
\end{aligned}
\end{equation}
\begin{equation}
\label{eq:26}
z_{l,n}^{\mathrm{mix}}
=\alpha z_{l,n}^{S}+(1-\alpha) z_{l,n}^{F},
\end{equation}
\begin{equation}
\label{eq:27}
w_{l,n}=\operatorname{Sigmoid}(\operatorname{Conv}(z_{l,n})),
\end{equation}
\begin{equation}
\label{eq:28}
h_{l,n}
=(1-w_{l,n})\odot h_{l,n-1}
+w_{l,n}\odot z_{l,n}^{\mathrm{mix}},
\end{equation}
where $z_{l,n}$ is the fused input, $\psi(\cdot)$ applies two pointwise convolutional layers separated by ReLU, $\operatorname{Conv}(\cdot)$ is a convolution layer, $\mathrm{Sorder}$ and $\mathrm{Forder}$ denote Hilbert spatial ordering and feature ordering producing $z_{l,n}^{S}$ and $z_{l,n}^{F}$, $\alpha\in(0,1)$ is a learnable sigmoid-bounded scalar balancing the two branches into $z_{l,n}^{\mathrm{mix}}$, $\odot$ denotes element-wise multiplication, and the element-wise gate $w_{l,n}$ controls the update from $h_{l,n-1}$ to $h_{l,n}$. The output head then predicts the target scene flow residual $\Delta flow_{\mathrm{pred}}$, giving the updated scene flow estimate:
\begin{equation}
\label{eq:29}
flow_{\mathrm{pred}}
=flow_{l,n-1}+\Delta flow_{\mathrm{pred}}.
\end{equation}
During inference, starting from noise $X^0$, the transport state integrates the velocity field derived from the predicted target residual $f_\theta(X^{\tau'},\tau'\mid c)=\Delta flow_{\mathrm{pred}}$ and evolves as follows:
\begin{equation}
\label{eq:30}
X^\tau=X^0+
\int_0^\tau
\frac{f_\theta(X^{\tau'},\tau'\mid c)-X^{\tau'}}{1-\tau'}
\,\mathrm d\tau',
\qquad \tau\in[0,1),
\end{equation}
where $\tau'$ is the integration variable and $c$ denotes dynamic guidance conditioning. In practice, Eq.~\eqref{eq:30} is discretized into finite steps over $\tau\in[0,1)$ and the integrated residual is added to $flow_{l,n-1}$ as in Eq.~\eqref{eq:29}, where implicit geometric conditioning updates with the evolving intermediate state $X^\tau$ inside each refinement round while cross-frame matching conditioning $mf_{l,n}$ updates across outer rounds.

\subsection{Hierarchical Displacement and Velocity Supervision}

Training combines a vector field loss supervising the velocity derived from direct scene flow residual prediction with a scene flow loss regularizing the predicted displacement, where gradients from these hierarchical losses backpropagate end to end through the predictor, dynamic guidance and correlation modules, and feature extraction network. At level $l$, dividing the residual difference by the remaining generation time yields the predicted velocity $v_{\mathrm{pred}}$, which is supervised against $v_{\mathrm{target}}$ by mean squared error $\mathcal L_{\mathrm{RF}}^l$, defined as:
\begin{equation}
\label{eq:31}
v_{\mathrm{pred}}
=\frac{\Delta flow_{\mathrm{pred}}-X^\tau}{1-\tau},
\end{equation}
\begin{equation}
\label{eq:32}
\mathcal L_{\mathrm{RF}}^l
=\frac{1}{N_{\mathrm b}N_l}
\sum_{b=1}^{N_{\mathrm b}}\sum_{i=1}^{N_l}
\left\|v_{\mathrm{pred},b,i}^l-v_{\mathrm{target},b,i}^l\right\|_2^2,
\end{equation}
where $N_{\mathrm b}$ denotes the batch size and $N_l$ denotes the number of supervised points at level $l$. The scene flow loss $\mathcal L_{\mathrm{flow}}^l$ penalizes displacement error against the ground-truth flow, formulated as:
\begin{equation}
\label{eq:33}
\mathcal L_{\mathrm{flow}}^l
=\frac{1}{N_{\mathrm b}N_l}
\sum_{b=1}^{N_{\mathrm b}}\sum_{i=1}^{N_l}
\left\|flow_{\mathrm{pred},b,i}^l-flow_{gt,b,i}^l\right\|_2,
\end{equation}
and the per-level and total objectives across all $L$ layers are defined as:
\begin{equation}
\label{eq:34}
\mathcal L^l
=\lambda_1\mathcal L_{\mathrm{flow}}^l
+\lambda_2\mathcal L_{\mathrm{RF}}^l,
\qquad
\mathcal L
=\sum_{l=0}^{L-1}{\gamma_l}\mathcal L^l,
\end{equation}
where $\lambda_1$ and $\lambda_2$ weight the scene flow and vector field losses, respectively, and $\gamma_l$ weights layer $l$.

\section{Experiments}

\subsection{Datasets and Evaluation Metrics}

Following prior protocols, we train on the synthetic FlyingThings3D~\cite{mayer2016large} dataset, which provides 25,000 scenes with ground-truth motion of randomly moving objects, and evaluate without fine-tuning on both FlyingThings3D and real-world KITTI~\cite{menze2015object} LiDAR scans, which comprise 200 training and 200 testing scenes with incomplete object geometries. Adopting the occlusion-removed preprocessing of~\cite{hplflownet} and the occlusion-retaining preprocessing of~\cite{FlowNet3D} yields four frame-pair evaluation subsets, where the occlusion-removed FlyingThings3D\textsubscript{s} contains 19,640 training and 3,824 testing frame pairs, the occlusion-retaining FlyingThings3D\textsubscript{o} contains 20,000 training and 2,000 testing frame pairs, and KITTI evaluation without fine-tuning uses 142 frame pairs for KITTI\textsubscript{s} and 150 frame pairs for KITTI\textsubscript{o} drawn from the annotated training split.

Following previous works~\cite{FlowNet3D,pointpwc,MSBRN,scoop}, we report six standard evaluation metrics.
\begin{itemize}
\item \textbf{EPE3D (m)} measures the mean 3D endpoint error over $N_{\mathrm{eval}}$ evaluated points with predicted and ground-truth displacements $flow_{\mathrm{pred},i}$ and $flow_{gt,i}$, calculated as:
\begin{equation}
\label{eq:36}
\mathrm{EPE3D}
=\frac{1}{N_{\mathrm{eval}}}
\sum_{i=1}^{N_{\mathrm{eval}}}
\left\|flow_{\mathrm{pred},i}-flow_{gt,i}\right\|_2.
\end{equation}
\item \textbf{Acc3DS} is the proportion of points whose 3D error stays below 0.05 m or 5\% relative error.
\item \textbf{Acc3DR} relaxes the threshold to 0.1 m absolute or 10\% relative error.
\item \textbf{Outliers3D} counts the proportion of points exceeding 0.3 m absolute or 10\% relative error.
\item \textbf{EPE2D (pixels)} computes the mean 2D endpoint error after projecting 3D scene flow onto the image plane.
\item \textbf{Acc2D} gives the proportion of points with 2D error below 3 pixels or 5\% relative error.
\end{itemize}

\begin{table*}[t]
	\centering
	\caption{Performance comparison on FlyingThings3D\textsubscript{s} and KITTI\textsubscript{s}. Results of compared methods are cited from their original papers, and accuracy and outlier values are reported as proportions. The best results are in \textbf{bold}, and the second-best are \underline{underlined}.}
	\label{tab:s}
	{\setlength{\tabcolsep}{4pt}
		\fontsize{8}{8}\selectfont
		\begin{tabular}{l|l|cccccc}
			\toprule
			Dataset          & Method            & EPE3D$\downarrow$ & Acc3DS$\uparrow$ & Acc3DR$\uparrow$ & Outliers3D$\downarrow$ & EPE2D$\downarrow$ & Acc2D$\uparrow$ \\
			\midrule
			\multirow{17}{*}{FlyingThings3D\textsubscript{s}} & FlowNet3D~\cite{FlowNet3D} & 0.1136 & 0.4125 & 0.7706 & 0.6016 & 5.9740 & 0.5692 \\
			& PointPWC-Net~\cite{pointpwc} & 0.0588 & 0.7379 & 0.9276 & 0.3424 & 3.2390 & 0.7994 \\
			& HALFlow~\cite{HALFlow} & 0.0492 & 0.7850 & 0.9468 & 0.3083 & 2.7555 & 0.8111 \\
			& FLOT~\cite{flot} & 0.0520 & 0.7320 & 0.9270 & 0.3570 & -- & -- \\
			& PV-RAFT~\cite{PV-RAFT} & 0.0461 & 0.8169 & 0.9574 & 0.2924 & -- & -- \\
			& RCP~\cite{rcp} & 0.0403 & 0.8567 & 0.9635 & 0.1976 & -- & -- \\
			& RMS-FlowNet++~\cite{RMS-FlowNet++} & 0.0290 & 0.9241 & 0.9810 & -- & -- & -- \\
			& 3DFlow~\cite{3DFlow} & 0.0281 & 0.9290 & 0.9817 & 0.1458 & 1.5229 & 0.9279 \\
			& Bi-PointFlowNet~\cite{Bi-PointFlowNet} & 0.0280 & 0.9180 & 0.9780 & 0.1430 & 1.5820 & 0.9290 \\
			& GRSAFlow~\cite{GRASF} & 0.0220 & 0.9520 & 0.9860 & 0.0990 & 1.2020 & 0.9490 \\
			& IHNet~\cite{ihnet} & 0.0191 & 0.9601 & 0.9865 & 0.0715 & 1.0918 & 0.9563 \\
			& MSBRN~\cite{MSBRN} & 0.0150 & 0.9730 & 0.9920 & 0.0560 & 0.8330 & 0.9700 \\
			& DifFlow3D~\cite{difflow3d} & 0.0111 & 0.9848 & 0.9953 & 0.0342 & 0.6033 & 0.9828 \\
			& GMSF~\cite{gmsf} & 0.0090 & \underline{0.9918} & \underline{0.9969} & 0.0255 & -- & -- \\
			& DiffSF~\cite{diffsf} & \textbf{0.0062} & \textbf{0.9954} & \textbf{0.9980} & \textbf{0.0141} & -- & -- \\
			& FlowMamba~\cite{flowmamba} & 0.0089 & 0.9861 & 0.9955 & 0.0243 & \underline{0.4946} & \textbf{0.9848} \\
			& RectifiedSF & \underline{0.0087} & 0.9887 & 0.9961 & \underline{0.0211} & \textbf{0.4928} & \underline{0.9830} \\
			\midrule
			\multirow{19}{*}{KITTI\textsubscript{s}} & FlowNet3D~\cite{FlowNet3D} & 0.1767 & 0.3738 & 0.6677 & 0.5271 & 7.2141 & 0.5093 \\
			& PointPWC-Net~\cite{pointpwc} & 0.0694 & 0.7281 & 0.8884 & 0.2648 & 3.0062 & 0.7673 \\
			& HALFlow~\cite{HALFlow} & 0.0622 & 0.7649 & 0.9026 & 0.2492 & 2.5140 & 0.8128 \\
			& FLOT~\cite{flot} & 0.0560 & 0.7550 & 0.9080 & 0.2420 & -- & -- \\
			& PV-RAFT~\cite{PV-RAFT} & 0.0560 & 0.8226 & 0.9372 & 0.2163 & -- & -- \\
			& RCP~\cite{rcp} & 0.0481 & 0.8491 & 0.9448 & 0.1228 & -- & -- \\
			& RMS-FlowNet++~\cite{RMS-FlowNet++} & 0.0270 & 0.9398 & 0.9767 & -- & -- & -- \\
			& 3DFlow~\cite{3DFlow} & 0.0309 & 0.9047 & 0.9580 & 0.1612 & 1.1285 & 0.9451 \\
			& Bi-PointFlowNet~\cite{Bi-PointFlowNet} & 0.0300 & 0.9200 & 0.9600 & 0.1410 & 1.0560 & 0.9490 \\
			& SCOOP~\cite{scoop} & 0.0190 & 0.9710 & 0.9850 & 0.1070 & -- & -- \\
			& GRSAFlow~\cite{GRASF} & 0.0220 & 0.9470 & 0.9760 & 0.1260 & 0.7480 & 0.9770 \\
			& IHNet~\cite{ihnet} & 0.0122 & 0.9779 & 0.9892 & 0.0913 & 0.4993 & 0.9862 \\
			& PVFT-Net~\cite{pvft} & 0.0160 & 0.9780 & 0.9910 & 0.1010 & -- & -- \\
			& MSBRN~\cite{MSBRN} & 0.0110 & 0.9710 & 0.9890 & 0.0850 & 0.4430 & 0.9850 \\
			& DifFlow3D~\cite{difflow3d} & 0.0070 & 0.9861 & \underline{0.9974} & 0.0762 & 0.2743 & \underline{0.9943} \\
			& GMSF~\cite{gmsf} & 0.0215 & 0.9622 & 0.9825 & 0.0984 & -- & -- \\
			& DiffSF~\cite{diffsf} & 0.0098 & 0.9859 & 0.9944 & 0.0831 & -- & -- \\
			& FlowMamba~\cite{flowmamba} & \underline{0.0062} & \underline{0.9876} & 0.9938 & \underline{0.0741} & \underline{0.2604} & 0.9919 \\
			& RectifiedSF & \textbf{0.0059} & \textbf{0.9921} & \textbf{0.9975} & \textbf{0.0736} & \textbf{0.2548} & \textbf{0.9963} \\
			\bottomrule
		\end{tabular}
	}
\end{table*}

\begin{table*}[!t]
	\centering
	\caption{Performance comparison on FlyingThings3D\textsubscript{o} and KITTI\textsubscript{o}. Results of compared methods are cited from their original papers, with entries containing fewer decimal places zero-padded and accuracy and outlier metrics given as proportions. The best results are in \textbf{bold}, and the second-best are \underline{underlined}. \textsuperscript{\ensuremath{\dagger}} marks RMS-FlowNet++ evaluated over all points for EPE3D and non-occluded points for accuracy, and \textsuperscript{\ensuremath{\ddagger}} marks geometry and RGB inputs on FlyingThings3D.}
	\label{tab:o}
	\setlength{\tabcolsep}{4.5pt}
	\renewcommand{\arraystretch}{1.0}
	\setlength{\aboverulesep}{1.5pt}
	\setlength{\belowrulesep}{1.5pt}
	\begin{tabular}{l|cccc|cccc}
		\toprule
		\multirow{2}{*}{Method} & \multicolumn{4}{c|}{FlyingThings3D\textsubscript{o}} & \multicolumn{4}{c}{KITTI\textsubscript{o}} \\
		\cmidrule(lr){2-5} \cmidrule(lr){6-9}
		& EPE3D$\downarrow$ & Acc3DS$\uparrow$ & Acc3DR$\uparrow$ & Outliers3D$\downarrow$ & EPE3D$\downarrow$ & Acc3DS$\uparrow$ & Acc3DR$\uparrow$ & Outliers3D$\downarrow$ \\
		\midrule
		FlowNet3D\textsuperscript{\ensuremath{\ddagger}}~\cite{FlowNet3D} & 0.1694 & 0.2537 & 0.5785 & 0.7890 & 0.1730 & 0.2760 & 0.6090 & 0.6490 \\
		FLOT~\cite{flot} & 0.1560 & 0.3430 & 0.6430 & 0.7000 & 0.1100 & 0.4190 & 0.7210 & 0.4860 \\
		FESTA\textsuperscript{\ensuremath{\ddagger}}~\cite{festa} & 0.1113 & 0.4312 & 0.7442 & -- & 0.0970 & 0.4490 & 0.8330 & -- \\
		RMS-FlowNet++ (FPS)\textsuperscript{\ensuremath{\dagger}}~\cite{RMS-FlowNet++} & 0.1130 & 0.7716 & 0.9004 & -- & -- & -- & -- & -- \\
		3DFlow~\cite{3DFlow} & 0.0630 & 0.7910 & 0.9090 & 0.2790 & 0.0730 & 0.8190 & 0.8900 & 0.2610 \\
		Bi-PointFlowNet~\cite{Bi-PointFlowNet} & 0.0730 & 0.7910 & 0.8960 & 0.2740 & 0.0650 & 0.7690 & 0.9060 & 0.2640 \\
		CMU-Flownet~\cite{CMU-Flownet} & 0.0540 & 0.8280 & 0.9220 & 0.2230 & 0.0650 & 0.8560 & 0.9110 & 0.2210 \\
		MSBRN~\cite{MSBRN} & 0.0530 & 0.8360 & 0.9260 & 0.2310 & 0.0440 & 0.8730 & 0.9500 & 0.2080 \\
		GRSAFlow~\cite{GRASF} & 0.0510 & 0.8540 & 0.9290 & 0.1920 & 0.0490 & 0.8790 & 0.9350 & 0.1940 \\
		PVFT-Net~\cite{pvft} & -- & -- & -- & -- & 0.0430 & 0.9400 & 0.9670 & 0.1640 \\
		DifFlow3D~\cite{difflow3d} & 0.0420 & 0.8960 & 0.9460 & 0.1290 & \underline{0.0240} & \underline{0.9620} & 0.9700 & \underline{0.0880} \\
		GMSF~\cite{gmsf} & \underline{0.0220} & \underline{0.9500} & \underline{0.9750} & \underline{0.0560} & 0.0330 & 0.9160 & 0.9590 & 0.1370 \\
		DiffSF~\cite{diffsf} & \textbf{0.0150} & \textbf{0.9670} & \textbf{0.9810} & \textbf{0.0350} & 0.0290 & 0.9450 & 0.9700 & 0.1300 \\
		FlowMamba~\cite{flowmamba} & 0.0340 & 0.9165 & 0.9531 & 0.0904 & 0.0280 & 0.9590 & \underline{0.9710} & 0.0960 \\
		RectifiedSF & 0.0301 & 0.9232 & 0.9560 & 0.0791 & \textbf{0.0232} & \textbf{0.9690} & \textbf{0.9741} & \textbf{0.0860} \\
		\bottomrule
	\end{tabular}
\end{table*}

\subsection{Implementation Details}

RectifiedSF is trained on FlyingThings3D for 560 epochs with a batch size of 4 in PyTorch on dual RTX 3090 GPUs and evaluated on both FlyingThings3D and KITTI. Following MSBRN~\cite{MSBRN}, we sample $N_0=8192$ points at level 0 and apply farthest point sampling (FPS) across layers to obtain $N_1=2048$, $N_2=512$, $N_3=256$, and $N_4=64$. Consistent with MSBRN~\cite{MSBRN} and DifFlow3D~\cite{difflow3d}, the number of refinement rounds at each refinement level is set to 4 during both training and testing, with 4-step inference per round for the main results. Optimization uses AdamW with $\beta_1=0.9$, $\beta_2=0.999$, and an initial learning rate of 0.001 under CosineAnnealingLR, while dynamic logit-normal sampling shifts probability toward later time steps across epochs compared with the fixed baseline of mean $-0.8$ and standard deviation $0.8$ in Fig.~\ref{bar chart}.

\subsection{Comparison on FlyingThings3D and KITTI}

Table~\ref{tab:s} compares RectifiedSF against state-of-the-art scene flow methods on the occlusion-removed FlyingThings3D\textsubscript{s} and KITTI\textsubscript{s} subsets. Relative to MSBRN~\cite{MSBRN}, RectifiedSF lowers EPE3D by 42.0\% on FlyingThings3D\textsubscript{s} and by 46.4\% on KITTI\textsubscript{s}, while outperforming the diffusion-based denoising model DifFlow3D~\cite{difflow3d} across both synthetic and real-world benchmarks. On FlyingThings3D\textsubscript{s}, RectifiedSF outperforms GMSF~\cite{gmsf} in EPE3D yet trails DiffSF~\cite{diffsf}, because DiffSF applies dense all-to-all global matching suited to synthetic scenes with uniform point density, low noise, and abundant correspondences. On real-world KITTI\textsubscript{s}, where sparse LiDAR scans exhibit occlusions, measurement noise, and non-corresponding points, dense global matching transfers less effectively, whereas RectifiedSF exceeds 99\% Acc3DS and achieves the best result on every reported metric. This synthetic-to-real generalization reflects pairing straight-path residual refinement with state-adaptive dynamic guidance conditioning and gated dual-branch Mamba propagation, which suppress bias where local correspondences are ambiguous.

On the occlusion-retaining subsets in Table~\ref{tab:o}, RectifiedSF maintains strong accuracy on FlyingThings3D\textsubscript{o} and achieves the best result on all four metrics on KITTI\textsubscript{o}, reducing EPE3D relative to MSBRN~\cite{MSBRN} by 43.21\% on FlyingThings3D\textsubscript{o} and by 47.27\% on KITTI\textsubscript{o}. Because occluded regions lack reliable point matches, updating warped geometric cues alongside cross-region Mamba sequence propagation sustains accurate displacement recovery across missing observations.

Table~\ref{tab:ablation_study} summarizes model size and computational complexity alongside accuracy. RectifiedSF attains higher accuracy on both subsets than DifFlow3D~\cite{difflow3d} with fewer parameters and lower FLOPs, while requiring only 5.89\% of the FLOPs and 36.52\% of the parameters of DiffSF~\cite{diffsf} alongside a 39.8\% EPE3D reduction on KITTI\textsubscript{s}. Compared with the Mamba-based FlowMamba~\cite{flowmamba}, RectifiedSF achieves lower EPE3D across KITTI\textsubscript{s}, KITTI\textsubscript{o}, and FlyingThings3D\textsubscript{o} using fewer parameters. Among the representative methods compared in Table~\ref{tab:runtime}, RectifiedSF achieves the lowest inference runtime at 154.58 ms.

\begin{table*}[!t]
	\centering
	\caption{Comparison of parameters and FLOPs for 8,192-point inputs on FlyingThings3D\textsubscript{s} and KITTI\textsubscript{s}. Parameters and FLOPs of compared methods are cited from their original papers when reported and measured by us on identical 8,192-point inputs otherwise, while accuracy values follow Table~\ref{tab:s}. The best results are in \textbf{bold}, and the second-best are \underline{underlined}.}
	\label{tab:ablation_study}
	\setlength{\tabcolsep}{5.5pt}
	\renewcommand{\arraystretch}{1.0}
	\setlength{\aboverulesep}{1.5pt}
	\setlength{\belowrulesep}{1.5pt}
	\begin{tabular}{l|cc|cc|cc}
		\toprule
		\multirow{2}{*}{Method} & \multicolumn{2}{c|}{FlyingThings3D\textsubscript{s}} & \multicolumn{2}{c|}{KITTI\textsubscript{s}} & \multicolumn{2}{c}{Complexity} \\
		\cmidrule(lr){2-3} \cmidrule(lr){4-5} \cmidrule(lr){6-7}
		& EPE3D$\downarrow$ & Outliers3D$\downarrow$ & EPE3D$\downarrow$ & Outliers3D$\downarrow$ & FLOPs (G)$\downarrow$ & Params (M)$\downarrow$ \\
		\midrule
		3DFlow~\cite{3DFlow} & 0.0281 & 0.1458 & 0.0309 & 0.1612 & \underline{22.358} & 4.772 \\
		MSBRN~\cite{MSBRN} & 0.0150 & 0.0560 & 0.0110 & 0.0850 & 24.832 & \underline{3.449} \\
		DifFlow3D~\cite{difflow3d} & 0.0111 & 0.0342 & 0.0070 & 0.0762 & 29.888 & 3.504 \\
		GMSF~\cite{gmsf} & 0.0090 & 0.0255 & 0.0215 & 0.0984 & 327.160 & 7.070 \\
		DiffSF~\cite{diffsf} & \textbf{0.0062} & \textbf{0.0141} & 0.0098 & 0.0831 & 364.619 & 9.277 \\
		FlowMamba~\cite{flowmamba} & 0.0089 & 0.0243 & \underline{0.0062} & \underline{0.0741} & -- & 6.000 \\
		RectifiedSF & \underline{0.0087} & \underline{0.0211} & \textbf{0.0059} & \textbf{0.0736} & \textbf{21.487} & \textbf{3.388} \\
		\bottomrule
	\end{tabular}
\end{table*}

\begin{table}[ht]
	\centering
	\caption{Runtime comparison for 8,192-point inputs on a single RTX 3090 GPU. Runtimes of compared methods are cited from DifFlow3D~\cite{difflow3d}, while RectifiedSF is measured under the default 4-step setting. The best result is in \textbf{bold}, and the second-best is \underline{underlined}.}
	\label{tab:runtime}
	\footnotesize
	\setlength{\tabcolsep}{3pt}
	\renewcommand{\arraystretch}{1.05}
	\begin{tabularx}{\columnwidth}{
			>{\hsize=1.2\hsize\linewidth=\hsize\centering\arraybackslash}X|
			>{\hsize=0.8\hsize\linewidth=\hsize\centering\arraybackslash}X|
			>{\hsize=1.2\hsize\linewidth=\hsize\centering\arraybackslash}X|
			>{\hsize=0.8\hsize\linewidth=\hsize\centering\arraybackslash}X
		}
		\toprule[1pt]
		Method & Runtime (ms) & Method & Runtime (ms) \\
		\midrule
		PV-RAFT~\cite{PV-RAFT} & 781.1 & FlowStep3D~\cite{flowstep3d} & 972.7 \\
		RCP~\cite{rcp} & 2854.6 & MSBRN~\cite{MSBRN} & \underline{221.1} \\
		DifFlow3D~\cite{difflow3d} & 229.7 & RectifiedSF & \textbf{154.58} \\
		\bottomrule[1pt]
	\end{tabularx}
\end{table}

\subsection{Evaluation on Waymo Open and Argoverse}

\textbf{Experimental Setup.} Following the pseudo-label target-domain protocol of DifFlow3D~\cite{difflow3d}, we evaluate outdoor LiDAR transfer on the Waymo Open Dataset~\cite{waymo} and Argoverse~\cite{argoverse} with ground points removed, XYZ-only inputs, 8192 randomly sampled points per frame, and no ground-truth poses. Waymo Open comprises 158,081 training and 39,987 validation frames, where the model is trained using prepared pseudo labels from 3DSFLabelling~\cite{3dsflabelling} and evaluated on the validation split. For Argoverse, we evaluate 450 point cloud pairs across 18 test sequences by adapting the FlyingThings3D-pretrained model with 3DSFLabelling pseudo labels without ground-truth scene flow supervision.

\Needspace{3\baselineskip}

\begin{table*}[t]
	\centering
	\caption{Performance comparison on the Waymo Open Dataset and Argoverse. All methods follow the evaluation protocol of DifFlow3D~\cite{difflow3d}, and results of compared methods are taken from~\cite{difflow3d}. The best results are in \textbf{bold}, and the second-best are \underline{underlined}. Sup. denotes supervision type, where None, Self, and Full denote unsupervised, self-supervised, and fully supervised methods, respectively. Ref. denotes publication venue, and \textsuperscript{*} marks methods retrained in~\cite{difflow3d} without ground-truth pose inputs.}
	\label{tab:waymo_rectifiedsf}
	\setlength{\tabcolsep}{3.5pt}
	\renewcommand{\arraystretch}{1.0}
	\setlength{\aboverulesep}{1.5pt}
	\setlength{\belowrulesep}{1.5pt}
	\begin{tabular}{lll|cccc|cccc}
		\toprule
		\multirow{2}{*}{Method} & \multirow{2}{*}{Sup.} & \multirow{2}{*}{Ref.} & \multicolumn{4}{c|}{Waymo Open Dataset} & \multicolumn{4}{c}{Argoverse} \\
		\cmidrule(lr){4-7} \cmidrule(lr){8-11}
		& & & EPE3D$\downarrow$ & Acc3DS$\uparrow$ & Acc3DR$\uparrow$ & Outliers3D$\downarrow$ & EPE3D$\downarrow$ & Acc3DS$\uparrow$ & Acc3DR$\uparrow$ & Outliers3D$\downarrow$ \\
		\midrule
		Fast-NSF~\cite{fastnsf} & None & ICCV'23 & 0.1060 & 0.7753 & 0.8899 & -- & 0.1180 & \textbf{0.6993} & \underline{0.8355} & -- \\
		SeFlow\textsuperscript{*}~\cite{seflow} & Self & ECCV'24 & 0.7008 & 0.1975 & 0.2319 & 0.9982 & 0.6230 & 0.1214 & 0.1571 & 0.9983 \\
		Flow4D\textsuperscript{*}~\cite{flow4d} & Full & RA-L'25 & 0.4887 & 0.2147 & 0.3131 & 0.9349 & 0.3310 & 0.2909 & 0.4460 & 0.8072 \\
		VoteFlow\textsuperscript{*}~\cite{VoteFlow2025} & Self & CVPR'25 & 0.6247 & 0.2093 & 0.2851 & 0.9756 & 0.5920 & -- & -- & 0.9792 \\
		DifFlow3D~\cite{difflow3d} & Self & TPAMI'26 & \underline{0.0317} & \underline{0.9396} & \underline{0.9685} & \underline{0.1952} & \underline{0.0830} & 0.6009 & 0.8333 & \underline{0.4527} \\
		RectifiedSF & Self & Ours & \textbf{0.0284} & \textbf{0.9470} & \textbf{0.9730} & \textbf{0.1930} & \textbf{0.0760} & \underline{0.6250} & \textbf{0.8480} & \textbf{0.4450} \\
		\bottomrule
	\end{tabular}
\end{table*}

\textbf{Results on Waymo Open.} Table~\ref{tab:waymo_rectifiedsf} shows that RectifiedSF achieves the lowest EPE3D among the compared methods. Compared with DifFlow3D, RectifiedSF reduces EPE3D by 10.41\%, while improving Acc3DS and Acc3DR by 0.0074 and 0.0045, respectively. Outliers3D is further reduced by 0.0022. Compared with Fast-NSF, an unsupervised reference method without target-domain pseudo-label training, RectifiedSF reduces EPE3D by 73.21\%, with improvements of 0.1717 and 0.0831 in Acc3DS and Acc3DR, respectively. These improvements achieve the best accuracy among the compared methods on Waymo Open under this protocol. Waymo Open spans large-scale outdoor driving scenes characterized by long-range sparsity, frequent occlusions, and large uncompensated displacements without ground-truth pose inputs. In such scenes, dynamic guidance conditioning updates warped local geometry and cross-frame matching as large displacements are refined, and the dual-branch Mamba predictor propagates global motion context across distant structures alongside local point cloud geometry.

\textbf{Results on Argoverse.} As reported in Table~\ref{tab:waymo_rectifiedsf}, RectifiedSF reduces EPE3D by 8.43\% relative to DifFlow3D. Acc3DS and Acc3DR increase by 0.0241 and 0.0147, respectively, while Outliers3D decreases by 0.0077. Under this target-domain pseudo-label protocol, RectifiedSF transfers effectively to real-world outdoor driving scenes without ground-truth pose inputs or ground-truth scene flow supervision. Compared with Fast-NSF, RectifiedSF reduces EPE3D by 35.59\% and improves Acc3DR by 0.0125. Overall, RectifiedSF achieves the best EPE3D and Acc3DR among the compared methods on Argoverse, as well as the lowest reported Outliers3D.

\subsection{Ablation Studies}

Table~\ref{tab:ablation_components} decomposes RectifiedSF into three structural groups to evaluate each component via EPE3D and Outliers3D on FlyingThings3D\textsubscript{s} and KITTI\textsubscript{s}.

\begin{table*}[t]
	\centering
	\caption{Ablation study on different components of RectifiedSF. All variants are trained from scratch under the same FlyingThings3D\textsubscript{s} protocol. The best results are in \textbf{bold}, and the second-best are \underline{underlined}.}
	\label{tab:ablation_components}
	\setlength{\tabcolsep}{5.5pt}
	\renewcommand{\arraystretch}{1.0}
	\setlength{\aboverulesep}{1.5pt}
	\setlength{\belowrulesep}{1.5pt}
	\begin{tabular}{l||cc|cc}
		\toprule
		\multirow{2}{*}{Method} & \multicolumn{2}{c|}{FlyingThings3D\textsubscript{s}} & \multicolumn{2}{c}{KITTI\textsubscript{s}} \\
		\cmidrule(lr){2-3} \cmidrule(lr){4-5}
		& EPE3D$\downarrow$ & Outliers3D$\downarrow$ & EPE3D$\downarrow$ & Outliers3D$\downarrow$ \\
		\midrule
		\multicolumn{5}{l}{\textbf{(a) Feature extraction network}} \\
		(i) Without Mamba & 0.0099 & 0.0274 & 0.0074 & 0.0762 \\
		(ii) Mamba \& Default order & 0.0097 & 0.0272 & 0.0071 & 0.0753 \\
		(iii) Mamba \& Z-order & 0.0095 & 0.0251 & \underline{0.0066} & 0.0748 \\
		(iv) Mamba \& Hilbert-order & \underline{0.0092} & \underline{0.0246} & \underline{0.0066} & \underline{0.0741} \\
		(v) Ours (Mamba \& Hybrid ordering) & \textbf{0.0087} & \textbf{0.0211} & \textbf{0.0059} & \textbf{0.0736} \\
		\midrule
		\multicolumn{5}{l}{\textbf{(b) Scene flow predictor}} \\
		(i) GRU-based & 0.0101 & 0.0288 & 0.0080 & 0.0785 \\
		(ii) F-order Mamba & \underline{0.0089} & \underline{0.0227} & \underline{0.0065} & \underline{0.0740} \\
		(iii) S-order Mamba & 0.0098 & 0.0274 & 0.0077 & 0.0781 \\
		(iv) Ours (F-order \& S-order Mamba) & \textbf{0.0087} & \textbf{0.0211} & \textbf{0.0059} & \textbf{0.0736} \\
		\midrule
		\multicolumn{5}{l}{\textbf{(c) Rectified Flow framework}} \\
		(i) Without Rectified Flow & 0.0121 & 0.0336 & 0.0087 & 0.0818 \\
		(ii) Without implicit geometric conditioning & \underline{0.0094} & \underline{0.0262} & \underline{0.0068} & \underline{0.0748} \\
		(iii) Implicit geometric conditioning \& Direct velocity prediction & 0.0134 & 0.0458 & 0.0094 & 0.0825 \\
		(iv) Ours (Implicit geometric conditioning \& Direct scene flow residual prediction) & \textbf{0.0087} & \textbf{0.0211} & \textbf{0.0059} & \textbf{0.0736} \\
		\bottomrule
	\end{tabular}
\end{table*}

\textbf{Feature extraction and point ordering.} Removing Mamba from the feature extraction network degrades both metrics across synthetic and real benchmarks in Table~\ref{tab:ablation_components}(a), confirming that sequence modeling strengthens contextual conditioning features. When Mamba operates on default unordered point clouds, the gain remains modest because point disorder restricts long-range dependency modeling. Introducing Z-order or Hilbert-order serialization yields substantial improvements on both datasets, while hybrid ordering achieves the best accuracy by pairing Hilbert spatial continuity at high resolution with Z-order encoding efficiency at intermediate scales so that multi-scale neighborhood context fuses effectively.

\textbf{Scene flow predictor.} In Table~\ref{tab:ablation_components}(b), replacing the MSBRN~\cite{MSBRN} GRU predictor with either single-branch Mamba variant lowers EPE3D and Outliers3D on both datasets, where F-order Mamba with feature ordering outperforms S-order Mamba with spatial ordering by propagating motion cues across feature-correlated points. Combining both branches through gated fusion attains the lowest error overall, uniting spatial proximity with non-local motion context where local correspondences remain ambiguous.

\textbf{Rectified Flow framework.} In Table~\ref{tab:ablation_components}(c), removing implicit geometric conditioning together with the Rectified Flow transport process, which includes intermediate state sampling, iterative velocity integration, and the vector field loss, yields a deterministic baseline supervised solely by the scene flow loss with the remaining network components unchanged. Introducing conditional Rectified Flow lowers EPE3D on both datasets and reduces Outliers3D by 37.2\% on FlyingThings3D\textsubscript{s}, demonstrating strong outlier suppression alongside higher overall accuracy. Dropping implicit geometric conditioning degrades accuracy across both benchmarks, confirming the value of encoding local geometry on source coordinates warped by the evolving flow estimate. Finally, direct scene flow residual prediction outperforms direct velocity prediction across both metrics on both datasets. Whereas the velocity target mixes object motion with independent per-point Gaussian noise, supervising the target scene flow residual directly in displacement space preserves inter-point motion relationships and constrains refinement errors on physical displacements, while the predicted residual and the current transport state determine the continuous update direction.

\begin{figure}[t]
	\centering
	\includegraphics[width=0.88\linewidth]{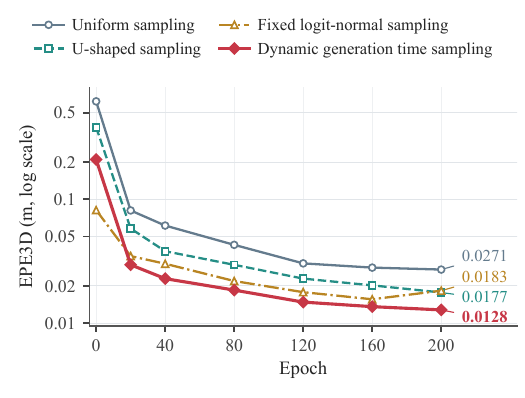}
	\caption{Training EPE3D over the first 200 epochs under the same learning rate schedule. Dynamic generation time sampling converges fastest and achieves the lowest EPE3D at epoch 200.}
	\label{time}
\end{figure}

\textbf{Dynamic generation time sampling.} Under identical optimizer and learning rate settings on FlyingThings3D, Fig.~\ref{time} tracks training EPE3D over the first 200 epochs for each time sampling strategy. Dynamic generation time sampling converges fastest and maintains the lowest training EPE3D throughout the plotted 200-epoch window. Although fixed early-biased logit-normal sampling matches this early convergence rate, maintaining static emphasis on early and intermediate time steps leaves endpoint regions under-supervised and yields higher subsequent training EPE3D. Linearly adjusting the logit-normal mean and standard deviation across epochs preserves rapid coarse motion learning initially while progressively shifting sampling mass toward late time steps for endpoint refinement.

\textbf{Number of inference steps.} Table~\ref{tab:inference_steps} evaluates 1, 2, 4, 8, and 16 inference steps per refinement round on FlyingThings3D\textsubscript{s}. Increasing steps from 1 to 4 improves all three accuracy metrics to optimal values of 0.0087 EPE3D, 0.0211 Outliers3D, and 0.9887 Acc3DS, while shared feature extraction and outer dynamic correlation keep the runtime increase from 144.10 ms to 154.58 ms at 7.3\%. Further increasing the number of steps to 8 and 16 raises runtime to 172.14 ms and 204.32 ms, respectively, and degrades accuracy, because intermediate prediction errors distort state-dependent geometric neighborhoods and propagate across successive updates once discretization gains saturate. Four steps therefore provide the best balance between accuracy and runtime among the evaluated settings.

\begin{table}[t]
	\centering
	\caption{Ablation study on the number of inference steps per refinement round on FlyingThings3D\textsubscript{s}. The best accuracy results are in \textbf{bold}.}
	\label{tab:inference_steps}
	\footnotesize
	\setlength{\tabcolsep}{3pt}
	\renewcommand{\arraystretch}{1.05}
	\begin{tabular}{ccccc}
		\toprule
		\shortstack{Inference steps}
		& EPE3D$\downarrow$
		& \shortstack{Outliers3D$\downarrow$}
		& \shortstack{Acc3DS$\uparrow$}
		& \shortstack{Runtime (ms)} \\
		\midrule
		1 & 0.0090 & 0.0226 & 0.9869 & 144.10 \\
		2 & 0.0089 & 0.0219 & 0.9873 & 148.46 \\
		4 & \textbf{0.0087} & \textbf{0.0211} & \textbf{0.9887} & 154.58 \\
		8 & 0.0090 & 0.0222 & 0.9872 & 172.14 \\
		16 & 0.0094 & 0.0244 & 0.9859 & 204.32 \\
		\bottomrule
	\end{tabular}
\end{table}

\begin{figure}[t]
	\centering
	\includegraphics[width=0.88\linewidth]{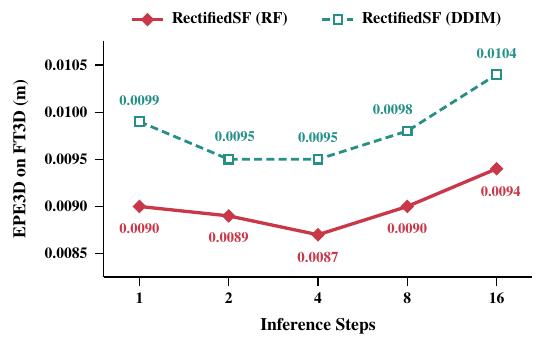}
	\caption{EPE3D comparison between RectifiedSF (RF) and RectifiedSF (DDIM) across 1, 2, 4, 8, and 16 inference steps on FlyingThings3D\textsubscript{s}. Only the Rectified Flow framework is replaced by DDIM~\cite{song2021ddim} with all other components unchanged, and both models are trained from scratch under the same schedule.}
	\label{fig:rf_vs_ddim}
\end{figure}

\textbf{Comparison of Rectified Flow and DDIM.} To compare the linear conditional reference paths of Rectified Flow against the curved paths of DDIM~\cite{song2021ddim} for few-step estimation, we construct RectifiedSF (DDIM) by replacing only the Rectified Flow framework in RectifiedSF with DDIM while keeping all other components unchanged, and train both models from scratch under the same schedule on FlyingThings3D\textsubscript{s}. Following the $\beta$ schedule and total diffusion steps $T = 1000$ of DifFlow3D~\cite{difflow3d}, RectifiedSF (DDIM) retains the same direct scene flow residual prediction as RectifiedSF (RF) to isolate the effect of the reference path, and performs deterministic reverse updates with $\eta = 0$ as in Fig.~\ref{architecture}. As shown in Fig.~\ref{fig:rf_vs_ddim}, RectifiedSF (RF) achieves lower EPE3D than RectifiedSF (DDIM) across all evaluated steps on FlyingThings3D\textsubscript{s}, reducing EPE3D by 9.1\% at 1 step from 0.0099 m to 0.0090 m and by 8.4\% at the optimal 4-step setting from 0.0095 m to 0.0087 m. Notably, 1-step RectifiedSF (RF) already outperforms the best 2-step and 4-step accuracy of RectifiedSF (DDIM) at 0.0095 m. When the number of inference steps increases to 8 and 16, both variants degrade, yet RectifiedSF (RF) maintains lower errors of 0.0090 m and 0.0094 m compared with 0.0098 m and 0.0104 m for RectifiedSF (DDIM).

\begin{figure}[t]
	\centering
	\includegraphics[width=0.88\linewidth]
	{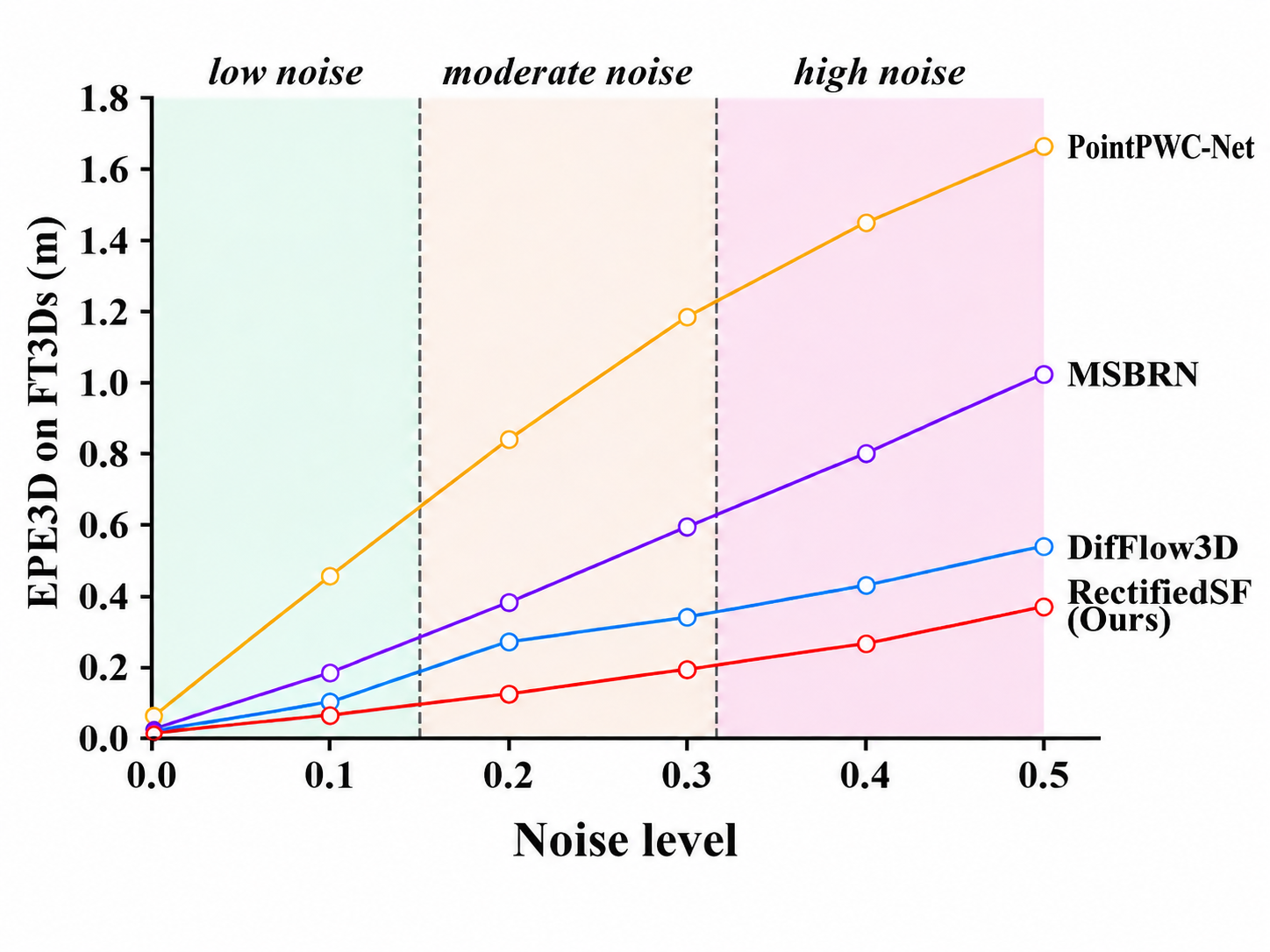}
	\caption{EPE3D robustness to input noise on FlyingThings3D\textsubscript{s}. Random Gaussian noise with standard deviation $\sigma$ from 0 to 0.5 is added to the input point clouds, and shaded regions mark low, moderate, and high noise levels.}
	\label{noise}
\end{figure}

\subsection{Noise Robustness Analysis}

As shown in Fig.~\ref{noise}, we compare the estimation errors of the compared methods across input noise levels. As the noise level increases, the estimation errors of all methods gradually increase, indicating that geometric perturbations reduce the reliability of cross-frame point correspondences and adversely affect motion estimation. In contrast, the error curve of RectifiedSF exhibits the slowest error growth. This robustness is consistent with our framework design, in which dynamic guidance conditioning provides local geometric and cross-frame matching cues updated with the current estimate, and the dual-branch Mamba predictor combines local point cloud geometry with global motion context through gated fusion to supply complementary motion information when local correspondences are affected by input noise.

\begin{table*}[t]
	\centering
	\caption{Inference stability on FlyingThings3D\textsubscript{s} across 10 initial-noise seeds under fixed weights. Results are reported as mean $\pm$ SD, with Outliers3D as proportions. The right panel reports 4-step reductions, 95\% confidence intervals, and two-sided Wilcoxon signed-rank $p$-values, where $p < 0.05$ and $p < 0.01$ indicate significance and strong significance, using a one-sample test against the deterministic baseline and a paired test against 1-step inference.}
	\label{tab:ft3ds_inference_seeds}
	{\setlength{\tabcolsep}{5pt}\fontsize{8}{9.5}\selectfont
		\renewcommand{\arraystretch}{1.05}
		\begin{tabular}{@{}lcccccc@{}}
			\toprule
			\multirow{2.0}{*}{Configuration}
			& \multicolumn{2}{c}{Overall Performance (10 Seeds)}
			& \multicolumn{4}{c}{Reduction by 4-Step Setting} \\
			\cmidrule(lr){2-3} \cmidrule(lr){4-7}
			& EPE3D (m)\,$\downarrow$
			& Outliers3D\,$\downarrow$
			& EPE3D (m)
			& 95\% CI (m)
			& Outliers3D
			& Wilcoxon $p$ \\
			\midrule
			Without Rectified Flow
			& 0.0121 & 0.0336
			& 0.0034 & [0.003396, 0.003404] & 0.0125 & 0.0020 \\
			RectifiedSF (1 step)
			& $0.0090 \pm 4.1\times 10^{-6}$ & $0.0226 \pm 3.6\times 10^{-5}$
			& 0.0003 & [0.000295, 0.000305] & 0.0015 & 0.0020 \\
			\midrule
			RectifiedSF (4 steps)
			& $\mathbf{0.0087} \pm 5.6\times 10^{-6}$ & $\mathbf{0.0211} \pm 2.9\times 10^{-5}$
			& \multicolumn{4}{c}{---} \\
			\bottomrule
	\end{tabular}}
\end{table*}

\subsection{Refinement Stability under Different Initial Noise}
To test reproducibility across initial noise realizations, we fix model weights and input point sampling across all 3,824 FlyingThings3D\textsubscript{s} test frame pairs and evaluate 10 random Gaussian noise seeds, sharing identical initial noise at every refinement scale between 1-step and 4-step inference for strictly paired comparisons.

As shown in Table~\ref{tab:ft3ds_inference_seeds}, RectifiedSF exhibits low sensitivity to variations in initial noise. Across the 10 random seeds, 4-step inference achieves a mean EPE3D of 0.0087 m with a standard deviation of $5.6 \times 10^{-6}$ m and a mean Outliers3D of 0.0211 with a standard deviation of $2.9 \times 10^{-5}$. Relative to the deterministic baseline without Rectified Flow, 4-step inference reduces EPE3D by an average of 0.0034 m, with a 95\% confidence interval from 0.003396 m to 0.003404 m, and Outliers3D by 0.0125. Compared with 1-step inference, 4-step inference achieves a mean EPE3D reduction of 0.0003 m based on per-seed paired differences, with a 95\% confidence interval from 0.000295 m to 0.000305 m, and reduces Outliers3D by 0.0015. This narrow interval lies clearly above zero, indicating that the error reduction consistently exceeds the random variation introduced by different initial noise. Moreover, 4-step inference achieves lower EPE3D than 1-step inference across all 10 paired runs, yielding a two-sided Wilcoxon signed-rank test $p$-value of 0.0020, well below the strong significance threshold of $p < 0.01$. These results confirm that, under fixed model weights and input sampling, the accuracy gain from 4-step refinement is statistically significant and consistently reproduced under different initial noise.

\begin{figure*}[!ht]
	\centering
	\includegraphics[width=0.90\linewidth]{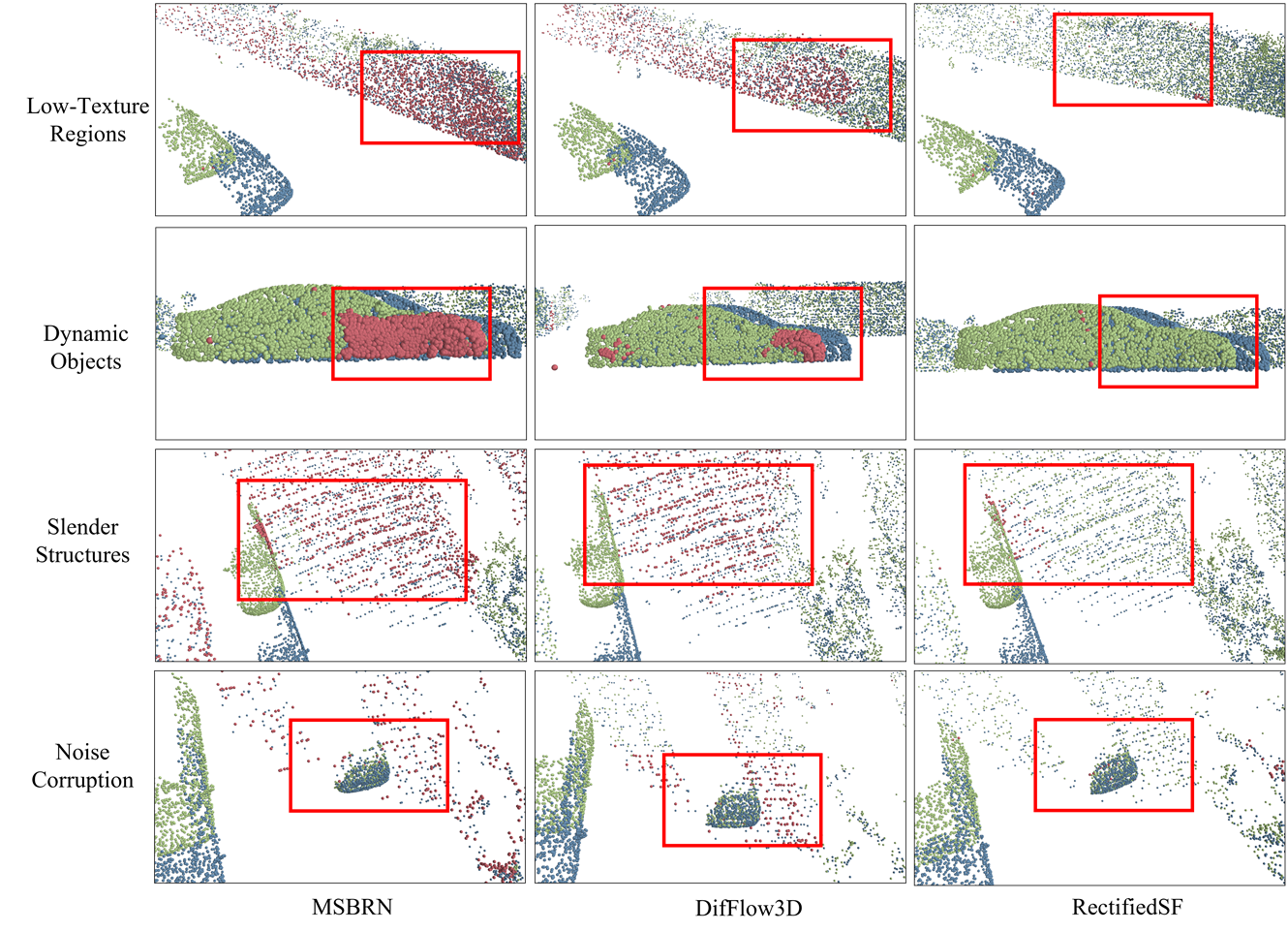}
	\caption{Visual results of MSBRN, DifFlow3D, and RectifiedSF on KITTI\textsubscript{s}. Green points represent the source point cloud, blue points represent the target point cloud, and red points represent inaccurately estimated source points in $PC_1$ that do not satisfy the Acc3DS threshold.}  
	\label{visual}
\end{figure*}

\subsection{Qualitative Results}

Fig.~\ref{visual} visualizes the scene flow estimation results on KITTI\textsubscript{s}, where green points represent the source point cloud, blue points represent the target point cloud, and red points denote source points in $PC_1$ whose predictions do not satisfy the Acc3DS threshold.

Compared with MSBRN~\cite{MSBRN} and DifFlow3D~\cite{difflow3d}, RectifiedSF produces fewer red mispredicted points across challenging scenarios. In geometrically smooth regions such as road surfaces and around slender structures, MSBRN and DifFlow3D produce dense or scattered red mispredicted points, whereas RectifiedSF yields more reliable correspondences, reduces these erroneous predictions, and preserves clear structural contours. For dynamic objects such as moving wheels, MSBRN and DifFlow3D leave large estimation errors, while RectifiedSF accurately estimates the motion field with noticeably fewer red points in the marked regions. Moreover, under noise corruption in Fig.~\ref{visual}, RectifiedSF preserves more reliable predictions with noticeably fewer red points than MSBRN and DifFlow3D.

\section{Discussion}

\subsection{Endpoint Accuracy in Few-Step Rectified Flow Inference}

In few-step inference for point cloud scene flow, Rectified Flow determines the update direction from the predicted target scene flow residual and progressively moves the intermediate state toward the ground-truth scene flow residual. Compared with Variance Preserving diffusion models, Rectified Flow constructs reference states that have lower noise variance and remain closer to the ground-truth residual at the same target coefficient. Specifically, when the ground-truth residual $X^1 = \Delta flow_{gt}$ is fixed and reference states with the same target coefficient $s \in (0, 1)$ are considered on both training reference paths in Fig.~\ref{architecture}, with $s = \tau$ for Rectified Flow and $s = \sqrt{\bar\alpha_k}$ from the forward noising schedule in Fig.~\ref{architecture}(a) for Variance Preserving diffusion, both states share the conditional mean $s X^1$, whereas the conditional covariances for Rectified Flow and Variance Preserving diffusion are $(1 - s)^2 I$ and $(1 - s^2) I$, respectively, where $I$ is the identity matrix matching the dimension of $X^1$. Because $(1 - s)^2 < 1 - s^2$ holds for every $s \in (0, 1)$, Rectified Flow reference states achieve a smaller expected squared distance to the ground-truth residual. Eqs.~\eqref{eq:7} and~\eqref{eq:8} also define a constant velocity target for each noise and target sample pair, so that a single update along this constant direction reaches the corresponding target endpoint along the conditional reference path even across large generation time intervals. This analysis is consistent with Fig.~\ref{fig:rf_vs_ddim} on FlyingThings3D\textsubscript{s}, where 1-step RectifiedSF (RF) achieves an EPE3D of 0.0090 m when all other components and the training schedule remain unchanged, whereas the lowest EPE3D achieved by RectifiedSF (DDIM) across all evaluated numbers of inference steps is 0.0095 m.

During inference, the network predicts the target residual $\Delta flow_{\mathrm{pred}}^\tau$ from the current transport state $X^\tau$, while intermediate updates improve the residual prediction made from the last intermediate state. Discretizing the integration step in Eq.~\eqref{eq:30} from $\tau$ to $\tau + \delta$ with $0 < \delta \le 1 - \tau$ and $a_\tau = \delta / (1 - \tau)$ yields
\begin{equation}
	\label{eq:error_contraction}
	\begin{aligned}
		X^{\tau+\delta}-\Delta flow_{gt}
		&=(1-a_\tau)(X^\tau-\Delta flow_{gt})\\
		&\quad+a_\tau(\Delta flow_{\mathrm{pred}}^\tau-\Delta flow_{gt}).
	\end{aligned}
\end{equation}
At the final step from $\tau = 1 - \delta$ to $1$, $a_\tau = 1$ makes the endpoint error equal to the prediction error of the target residual from the last intermediate state $X^{1-\delta}$. Whereas 1-step inference estimates the endpoint directly from initial Gaussian noise, multi-step inference refines this prediction using the displacement estimate updated in earlier steps. On FlyingThings3D\textsubscript{s}, 4-step inference outperforms 1-step inference across all 10 paired initial-noise seeds in Table~\ref{tab:ft3ds_inference_seeds}, whereas increasing the number of inference steps to 8 or 16 accumulates intermediate prediction errors in $X^{1-\delta}$ and increases EPE3D in Table~\ref{tab:inference_steps}.

\subsection{Dual-Branch Mamba Motion Propagation under Ambiguous Local Correspondences}

The dual-branch Mamba predictor provides non-local motion cues where local correspondences are ambiguous while preserving local geometry that distinguishes different moving objects. Adjacent points across motion boundaries often belong to different objects, whereas sparse LiDAR sampling separates visible parts of the same object, and sorting by the feature-ordering scores in Eq.~\eqref{eq:22} places points with related motion features adjacent along the sequence so that motion cues propagate beyond spatial neighborhoods and directly across spatially separated parts. When different objects share similar local features, the spatial-ordering branch distinguishes those objects through the spatial locality preserved by Hilbert ordering. Bidirectional scans~\cite{bimamba} over both branches propagate global motion context with linear $O(N)$ scan complexity, whereas dense global matching methods~\cite{gmsf,diffsf} require $O(N^2)$ pairwise interactions. On KITTI\textsubscript{s}, Table~\ref{tab:ablation_components}(b) shows that the feature-ordering branch achieves an EPE3D of 0.0065 m compared with 0.0077 m for the spatial-ordering branch, while integrating both branches lowers EPE3D to 0.0059 m. In Fig.~\ref{visual}, RectifiedSF produces fewer mispredicted points than MSBRN and DifFlow3D on flat road surfaces and around slender structures while preserving clear structural contours.

Selective scanning propagates motion information along the point sequence, while gated updates control the influence of current matching evidence on the previous hidden state $h_{l,n-1}$. In Eq.~\eqref{eq:19}, the input-dependent discretization and projection parameters $\Delta$, $B$, and $C$ determine how the previous state is preserved, how current point features are integrated into the state, and how sequence context is projected to the output. The scalar weight $\alpha$ in Eq.~\eqref{eq:26} balances the outputs of the two branches, while the element-wise gate $w_{l,n}$ in Eqs.~\eqref{eq:27} and~\eqref{eq:28} controls the update from the previous hidden state to the combined branch features. Accordingly, the element-wise gate $w_{l,n}$ dynamically balances prior hidden motion cues and newly integrated matching features based on the current input.

\subsection{How Residual Targets and Ordered Sequence Propagation Jointly Improve Endpoint Prediction}

Direct scene flow residual prediction provides the dual-branch Mamba predictor with a displacement target that leverages inter-point motion relationships, while the dual-branch Mamba predictor propagates motion cues from points with reliable correspondences to points with ambiguous local correspondences, which improves residual prediction accuracy at these points and thus the endpoint estimate. By Eq.~\eqref{eq:9}, the displacements of points on the same rigid object are determined by a common rotation and translation, so that given the scene flow estimate from the previous iteration, reliable correspondences at neighboring points provide cues for the displacement that remains to be refined at the current point. The velocity target in Eq.~\eqref{eq:8} also contains Gaussian noise sampled independently at each point, which provides no cue from neighboring motion, whereas direct residual supervision aligns the learning target with the physical displacement that remains to be refined so that the predictor estimates this displacement using shared motion cues from the hidden state. By Eq.~\eqref{eq:error_contraction}, $a_\tau = 1$ holds at the final step, where the residual prediction error directly determines the endpoint error. In Table~\ref{tab:ablation_components}(c), replacing direct velocity prediction with direct scene flow residual prediction under the fixed dual-branch Mamba predictor reduces FlyingThings3D\textsubscript{s} EPE3D from 0.0134 m to 0.0087 m, whereas in Table~\ref{tab:ablation_components}(b), replacing the dual-branch Mamba predictor with a GRU under the retained residual target increases EPE3D by 16.1\% on FlyingThings3D\textsubscript{s} and by 35.6\% on KITTI\textsubscript{s}.

\section{Conclusion}

In this paper, we presented RectifiedSF, introducing conditional Rectified Flow as an effective and lightweight generative framework for 3D point cloud scene flow estimation. Our study demonstrates that pairing linear conditional reference paths with direct scene flow residual prediction, state-dependent dynamic guidance, and ordered dual-branch Mamba propagation unifies generative refinement, real-world generalization, and low-latency inference within a two-frame framework. Evaluations across synthetic and outdoor LiDAR benchmarks verify that this formulation maintains accuracy under sparsity, occlusion, and coordinate perturbations without dense global attention or ground-truth pose inputs. In future work, we will extend this two-frame framework to multi-frame point cloud sequences to strengthen temporal consistency under prolonged occlusions, reduce reliance on target-domain pseudo labels for outdoor adaptation, and explore adaptive inference step allocation for low-latency autonomous driving perception.

\bibliographystyle{IEEEtran}
\bibliography{IEEEabrv,reference}


\end{document}